\documentclass{article}

\PassOptionsToPackage{numbers,compress}{natbib}
\usepackage[final,main]{neurips_2026}

\usepackage[T1]{fontenc}

\usepackage[colorlinks=true, linkcolor=blue, citecolor=blue, urlcolor=blue]{hyperref}
\usepackage{url}
\usepackage{booktabs}
\usepackage{array,tabularx}
\usepackage{amsfonts}
\usepackage{nicefrac}
\usepackage{microtype}
\usepackage{xcolor}
\usepackage{colortbl}
\usepackage{amsmath,amssymb,amsthm,mathtools,bm}
\usepackage{bbm}
\usepackage{multirow}
\usepackage{graphicx}
\usepackage{caption}
\usepackage{wrapfig}
\usepackage{algorithm}
\usepackage{algorithmic}
\usepackage{enumitem}
\usepackage{pifont}
\usepackage{tikz}
\usetikzlibrary{arrows.meta,positioning,backgrounds,fit}

\usepackage{pgfplots}
\pgfplotsset{compat=1.18}
\newtheorem{assumption}{Assumption}
\newtheorem{definition}{Definition}
\newtheorem{theorem}{Theorem}
\newtheorem{proposition}{Proposition}
\newtheorem{lemma}{Lemma}
\newtheorem{corollary}{Corollary}
\newtheorem{remark}{Remark}

\newcommand{\R}{\mathbb{R}}
\newcommand{\E}{\mathbb{E}}
\newcommand{\Prob}{\mathbb{P}}
\newcommand{\TV}{\mathrm{TV}}

\newcommand{\norm}[1]{\left\lVert #1 \right\rVert}

\newcommand{\xtoP}{\xrightarrow{\mathbb{P}}}

\title{A Favorable Regime Between ODE and SDE for Few-Step Diffusion Sampling}

\author{%
  Yihao Bu \quad Dan Lian \quad Zhenguo Gao\thanks{Corresponding author.} \\
  Mathematics, Shanghai Jiao Tong University \\
  \texttt{2023byh@sjtu.edu.cn} \quad \texttt{lian.dan@sjtu.edu.cn} \quad \texttt{gaozheng@sjtu.edu.cn}
}

\begin{document}

\maketitle

\begin{abstract}
Few-step diffusion sampling sharpens the tension between ODE and SDE dynamics. At low numbers of function evaluations (NFE), ODE and SDE samplers can reach different quality--coverage operating points, and added stochasticity need not increase Recall. The challenge is therefore not simply whether stochasticity should be added, but which driver properties allow stochastic correction to contribute diffusion without losing finite-step control. We show that this tradeoff is governed by two driver-level quantities, the asymptotic covariance $Q$, which sets the effective diffusion level on the ODE-to-SDE spectrum, and the Poisson solution norm $C_\chi$, which controls the finite-step remainder. Gaussian drivers have $C_\chi = \infty$, so this finite-step remainder is not uniformly controlled by the same bound.
Balancing the diffusion level set by $Q$ with the finite-step control set by $C_\chi$ formalizes a favorable regime for bounded structured drivers with intermediate diffusion strength. This regime directly gives a structured correction method, instantiated as Fast-Driver Sampler (FDS) with the shuffled-Lorenz driver. FDS delivers substantial improvements in few-step sampling quality on DiT-XL/2 and EDM2, outperforming ODE and SDE baselines and advancing the quality--compute frontier of training-free diffusion sampling. At fixed NFE, it reduces FID over ODE by up to 17.5\% on DiT and 15.4\% on EDM2.
Code is available in our \href{https://github.com/boolyes1/FDS}{GitHub repository}.
\end{abstract}
\section{Introduction}

Diffusion models have emerged as the dominant paradigm for high-fidelity image synthesis~\cite{sohldickstein2015nonequilibrium,ho2020ddpm,song2021score_sde,dhariwal2021diffusion,rombach2022high}. Their sampling cost, however, remains a central bottleneck. Under tight budgets, practitioners typically move toward two endpoints. ODE-based samplers such as DDIM~\cite{song2021ddim}, DPM-Solver~\cite{lu2022dpmsolver}, DPM++~\cite{lu2022dpmpp}, and UniPC~\cite{zhao2023unipc} discretize the probability-flow ODE and achieve strong image quality with NFE $\leq 20$. SDE-based samplers~\cite{ho2020ddpm,song2021score_sde} instead inject noise at each denoising step, preserving the reverse-time stochastic formulation but often incurring larger discretization error at small step budgets. This creates a practical tradeoff in the low-NFE regime. ODE samplers are stable but may sacrifice diversity, whereas standard SDE sampling can become brittle and may fail to consistently improve quality~\cite{bao2022analytic,karras2022edm,ma2024sit}. The benefit of stochastic correction therefore depends on the pretrained model and the available sampling budget~\cite{karras2022edm,ma2024sit}.

Recent augmented-dynamics approaches such as TADA~\cite{tada2025} show that moving beyond canonical ODE trajectories can improve low-NFE sampling. Yet low-NFE stochastic correction is delicate. Too little diffusion leaves the ODE behavior unchanged, too much or poorly controlled diffusion can degrade quality, and the same nominal noise scale can behave differently under different drivers and protocols. Existing methods and analyses of the ODE and SDE endpoints~\cite{lu2022dpmsolver,deveney2023odesdegap} do not explain which driver-level properties make stochastic correction reliable in this regime. The missing link is a way to separate how much diffusion a driver adds from whether that correction remains controlled under a small step budget. This leads to the following three questions.

\begin{itemize}[leftmargin=1.25em,itemsep=1pt,topsep=2pt]
\item \makebox[2.2em][l]{\textbf{Q1.}}\parbox[t]{\dimexpr\linewidth-2.2em\relax}{What driver-level quantities separate diffusion strength from finite-step control under stochastic correction?}
\item \makebox[2.2em][l]{\textbf{Q2.}}\parbox[t]{\dimexpr\linewidth-2.2em\relax}{How do diffusion strength and finite-step control jointly define a favorable regime between ODE and SDE sampling?}
\item \makebox[2.2em][l]{\textbf{Q3.}}\parbox[t]{\dimexpr\linewidth-2.2em\relax}{How can these structural properties be turned into a controlled correction method for few-step sampling?}
\end{itemize}

\begin{figure}[t]
  \centering
  \includegraphics[width=\linewidth]{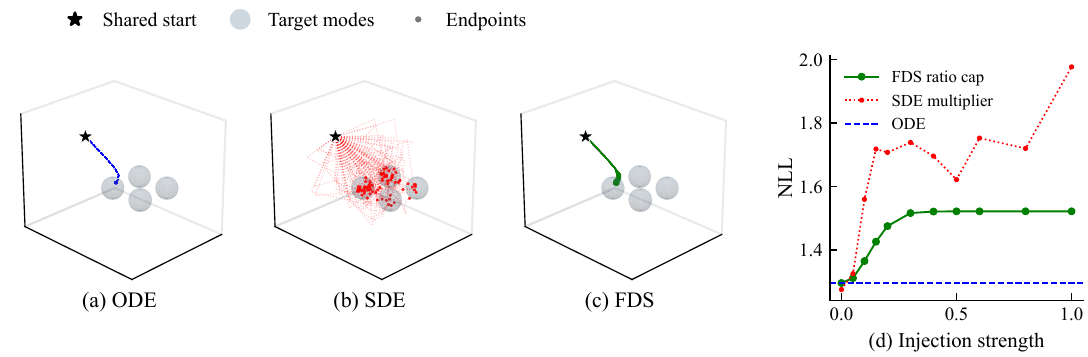}
\caption{Unconditional four-mode Gaussian-mixture toy, NFE$=8$. Each method displays all 80 trajectories from one shared start (star), so ODE paths coincide. Shaded regions mark all four target modes and dots mark endpoints. FDS spreads locally, while SDE explores more widely. Panel (d) shows how endpoint negative log-likelihood (NLL) varies with each method's injection control, the ratio cap for FDS and the noise multiplier for SDE. The figure illustrates local trajectory spread from a fixed initial state.}
  \label{fig:trajectory}
\end{figure}

We address these questions with a fast--slow framework in which the noise driver evolves on a faster timescale than the denoising trajectory. This view separates how much diffusion a driver contributes from whether that correction remains controlled at finite NFE. The resulting decomposition leads to a favorable-regime condition between the ODE and SDE endpoints, gives driver screening and ranking criteria, and specifies a controlled injection protocol. We instantiate this structured correction method as Fast-Driver Sampler (FDS) using a shuffled-Lorenz driver. Figure~\ref{fig:trajectory} gives a visual preview of the controlled-spread mechanism.

The main contributions are as follows.
\begin{itemize}[leftmargin=1.25em,itemsep=1pt,topsep=2pt]
\item We develop a fast--slow decomposition that separates the limiting diffusion contribution from the finite-step driver remainder. This identifies the asymptotic covariance $Q$ as the diffusion-strength quantity and the Poisson-solution scale $C_\chi$ as the finite-step control quantity, explaining why standard Gaussian injection can add diffusion while lacking the same uniform finite-step control.
\item The decomposition yields a budget-dependent favorable regime between the ODE and SDE endpoints. It predicts when stochastic correction is too weak, when it becomes uncontrolled, and when an intermediate structured driver should help, giving eligibility and ranking rules from stationary driver statistics.
\item These structural rules are instantiated as Fast-Driver Sampler (FDS), a gated and ratio-clipped correction protocol using the top-ranked shuffled-Lorenz driver. FDS delivers substantial FID reductions on DiT-XL/2 and EDM2 at fixed NFE, surpassing ODE and SDE baselines. The gains extend to DDIM and MS-COCO text-to-image generation.
\end{itemize}

\section{Related Work}
\label{sec:related}

\textbf{ODE--SDE interpolation and structured stochastic correction.}
The tension between ODE and SDE samplers has been widely documented.
EDM~\cite{karras2022edm} showed that the optimal amount of stochasticity depends on the pretrained model, while Ma et al.~\cite{ma2024sit} found that ODE sampling can outperform SDE sampling at low NFE.
Cao et al.~\cite{odevsde2023optimalchoice} analyze how the timing of score errors affects sampling quality in the zero-diffusion and large-diffusion limits.
Pandey et al.~\cite{pandey2024faststochastic} develop splitting integrators that improve stochastic sampling by coordinating updates of data, auxiliary, and noise variables.
Schaeffer et al.~\cite{schaeffer2025stochasticity} further study how a
time-dependent stochasticity parameter changes the sampling distribution
through a Kullback--Leibler (KL) divergence analysis. A parallel line of work adapts stochasticity
across sampling steps, for example by learning per-step stochastic coefficients
through distillation~\cite{wang2025adaptive}.

Algorithmic approaches modify different parts of the sampling process. RESTART~\cite{xu2023restart} alternates ODE updates with re-noising cycles, allocating evaluations to error contraction. TADA~\cite{tada2025} uses training-free augmented dynamics and provides a released comparator on EDM2. Particle resampling~\cite{liu2024correcting} corrects the generation distribution using importance weights over multiple candidates, while AYS~\cite{sabour2024ays} optimizes the time grid at a fixed NFE budget. These methods act on the trajectory, candidate population, or evaluation schedule. FDS studies the injected driver within a single trajectory, separating its diffusion contribution from its finite-step remainder through the $Q$--$C_\chi$ decomposition.

\textbf{Fast-slow and averaging theory.}
Stochastic averaging theory~\cite{khasminskii1968averaging,pavliotis2008multiscale}
provides the classical framework for analyzing systems with fast ergodic
fluctuations coupled to slow dynamics. Recent work has developed quantitative
versions of this principle. Xie and Yang~\cite{xie2021diffusion} establish
diffusion approximation rates through Poisson equations in Hilbert space, and
Crisan et al.~\cite{crisan2026poisson} obtain uniform-in-time bounds under
locally Lipschitz coefficients and strong exponential stability. Cordero-Encinar et al.~\cite{encinar2025sampling}
apply slow-fast averaging to estimate intermediate scores along a diffusion
path, where the fast component is an auxiliary dynamics targeting the
conditional distribution used to estimate the score.

Our use of this machinery is complementary. Existing averaging analyses mainly
support score estimation or limiting diffusion approximations. The few-step
sampling question instead asks which injected corrections remain controlled
before the limiting approximation becomes accurate. The next section applies
this fast--slow viewpoint to low-NFE stochastic correction.
 
\section{The Fast--Slow Framework}
\label{sec:prelim}

We instantiate this viewpoint by perturbing the denoising trajectory with a fast
driver. This gives three sampler-level consequences, an ODE-recovery
limit, an effective-SDE limit, and a finite-step decomposition. The key
separation is between the limiting diffusion induced by the driver and the
finite-step remainder left by its temporal correlation. The limiting covariance describes accumulated diffusion, while the remainder and finite-window covariance characterize the approximation at the available step budget. Together, they provide the quantities used for driver selection below.

\textbf{Notation.}
The sampler state has dimension $d$, and the driver output has dimension $m$. The driver state space is $\mathsf Y$, with invariant law $\mu$. For measurable $A\subseteq\mathsf Y$, $K(y,A)=\Pr(y_{k+1}\in A\mid y_k=y)$ is its Markov transition kernel. The centered observable $v\colon\mathsf Y\to\mathbb R^m$ satisfies $\int v\,d\mu=0$. We write $(Kg)(y)=\int g(z)K(y,dz)$ for its action on functions. The driver filtration is $\mathcal F_k=\sigma(y_0,\ldots,y_k)$. The finite sampling horizon is $T$, and $f\colon[0,T]\times\mathbb R^d\to\mathbb R^d$ is the backbone drift. We normalize sampling time to $T=1$ when identifying the step count with NFE.

\textbf{Fast--slow corrected sampling.}
Let $\Phi_k : \mathbb{R}^d \to \mathbb{R}^d$ denote one step of a single-pass backbone ODE sampler (e.g., DDIM~\cite{song2021ddim}, DPM++~\cite{lu2022dpmpp}) with step size $h = 1/N$ and $t_k=kh$, so that $\mathrm{NFE}=N$. We consider the corrected update
\begin{equation}
x_{k+1} = \Phi_k(x_k) + u_k,
\qquad
u_k = \sqrt{h}\,\tau_k\,\sigma(t_k)\,\xi_k,
\label{eq:fastslow}
\end{equation}
Here $\tau_k\in\mathbb R$ is the scalar injection strength, $\sigma(t)\in\mathbb R^{d\times m}$ maps the driver into the sampler state, and $\xi_k=v(y_k)\in\mathbb R^m$ is generated by $y_{k+1}\sim K(y_k,\cdot)$. In implementation, $\sigma$ includes the backbone noise scale and fixed broadcast. Within each comparison, all drivers share this map, the $\tau_k$ schedule, preprocessing, gate, and clipping rule. We write
\[
a_k := \tau_k\,\sigma(t_k) \in \mathbb{R}^{d \times m},
\qquad
X^{(N)}(t) := x_{\lfloor Nt \rfloor}
\]
for the effective injection matrix and the piecewise-constant interpolation, respectively.

This formulation is governed by two quantities, $Q$ and $C_\chi$. They capture the limiting diffusion strength and the finite-step remainder, respectively.

\textbf{Asymptotic covariance.}
$Q\in\mathbb R^{m\times m}$ is the long-run covariance of the accumulated driver, and $B_t$ denotes standard $m$-dimensional Brownian motion.
\[
\frac{1}{\sqrt n}\sum_{j<n}\xi_j
\Rightarrow
Q^{1/2}B(1),
\]
so $Q$ determines the diffusion coefficient in the effective SDE limit. Each driver output can be decomposed into an unpredictable (martingale) increment and a telescoping correction that accounts for temporal correlation. Under this decomposition,
\[
Q
=
\lim_{n\to\infty}\frac1n\,
\mathbb{E}\!\left[
\left(\sum_{j=0}^{n-1}\Delta M_{j+1}\right)
\left(\sum_{j=0}^{n-1}\Delta M_{j+1}\right)^{\!\top}
\right],
\]
where $\Delta M_{k+1}:=\chi(y_{k+1})-K\chi(y_k)$ and $\chi:=(I-K)^{-1}v$ is the Poisson solution, informally the per-step temporal-correlation correction. The accumulated sampling-level decomposition is given in Equation~\eqref{eq:decomp}, and the driver-level martingale--coboundary identity is recalled in Appendix~\ref{app:key_lemmas}.

\textbf{Finite-step structure.}
$C_\chi$ is the Poisson solution norm controlling the finite-step remainder.
\[
C_\chi := \sup_y \|\chi(y)\|.
\]
Bounded $C_\chi$ provides uniform finite-step control of the driver coboundary term and is therefore the key structural quantity for low-NFE behavior. In the effective limit, $Q=0$ gives the backbone ODE, while $Q=I$ gives isotropic driver diffusion through $\tau\sigma$. Other positive semidefinite covariances provide structured stochastic corrections. For i.i.d.\ Gaussian injection, $K(y,A)=\mu(A)$ with $\mu=\mathcal N(0,I_m)$ and $v(y)=y$. Thus $(Kv)(y)=\int z\,\mu(dz)=0$, so $(I-K)v=v$. The centered Poisson solution is therefore $\chi=v=y$, and $C_\chi=\sup_y\|y\|=\infty$.
Thus Gaussian injection has the standard asymptotic diffusion strength ($Q=I$) but lacks the uniform finite-step control available to bounded drivers. The next section makes this separation precise.
\section{Theoretical Analysis}
\label{sec:analysis}

To make this separation precise, we work under five assumptions, stated formally in Appendix~\ref{app:system_model}. Assumptions~\ref{ass:backbone}, \ref{ass:schedule}, and~\ref{ass:bounded} are standard finite-horizon regularity conditions on the backbone solver, the injection schedule, and the corrected trajectory. In particular, Assumption~\ref{ass:bounded} only requires finite-window tightness, ensuring that the corrected trajectory remains controlled on the time horizon of interest.

Assumption~\ref{ass:poisson} requires zero mean together with Poisson solvability, which enables the martingale--coboundary decomposition, but does \emph{not} require the stronger uniform bound $C_\chi=\sup_y\|\chi(y)\|<\infty$. Assumption~\ref{ass:fclt} is a functional central limit theorem with asymptotic covariance $Q\succeq0$, which identifies the effective diffusion coefficient. Appendix~\ref{app:sources} gives the driver-specific verification, including Gaussian and AR(1), and distinguishes the continuous-time Lorenz reference from its numerical discretization.

\subsection{Limits, Error Bounds, and Benefit Decomposition}
\label{sec:asymptotic}

We now translate the driver decomposition into consequences at the sampling level. The key point is that the accumulated correction splits into two terms with different roles. By the martingale--coboundary decomposition in Appendix~\ref{app:key_lemmas},
\begin{equation}
\sum_{j=0}^{\lfloor Nt\rfloor-1} u_j = M_N(t)+R_N(t),
\label{eq:decomp}
\end{equation}
where
\[
M_N(t)=\frac{1}{\sqrt N}\sum_{j=0}^{\lfloor Nt\rfloor-1} a_j\Delta M_{j+1},
\qquad
R_N(t)=\frac{1}{\sqrt N}\sum_{j=0}^{\lfloor Nt\rfloor-1}a_j\bigl(\chi(y_j)-\chi(y_{j+1})\bigr).
\]
The martingale term $M_N$ determines the effective diffusion coefficient in the large-$N$ limit. The coboundary term $R_N$ is a telescoping remainder that disappears from the formal SDE limit only when the Poisson solution is sufficiently controlled. 

The next results isolate these effects. Full proofs are deferred to Appendix~\ref{app:main_theorems}.

\begin{theorem}[ODE Recovery]
\label{thm:ode_recovery}
Under Assumptions~\ref{ass:backbone}, \ref{ass:poisson}, \ref{ass:schedule}, and~\ref{ass:bounded}, if $\sqrt{N}\max_{0\le k<\lfloor NT\rfloor}|\tau_k| \to 0$, then $X^{(N)} \xtoP X$ in $\mathcal{D}([0,T];\mathbb{R}^d)$, where $X$ is the backbone ODE solution.
\end{theorem}

Theorem~\ref{thm:ode_recovery} serves as a consistency check. As the accumulated injection strength $\sqrt{N}\max_k |\tau_k|$ vanishes, the driver leaves no asymptotic trace, so any improvement from stochastic correction must be a finite-step effect. At fixed injection strength, by contrast, the accumulated driver contribution persists, and the relevant question becomes which properties of the driver control the resulting behavior.

\begin{theorem}[Effective SDE Limit] 
\label{thm:sde_limit} 
Under Assumptions~\ref{ass:backbone}--\ref{ass:bounded}, if $\tau_{\lfloor Nt\rfloor}\to\tau(t)$ for almost every $t$ and 
$\max_{j \le NT}\|\chi(y_j)\| = o_{\Prob}(\sqrt{N})$, then 
$X^{(N)} \Rightarrow X$ in $\mathcal{D}([0,T];\mathbb{R}^d)$, where $X$ solves the following SDE with backbone drift $f$ and standard $m$-dimensional Brownian motion $B_t$
\begin{equation} 
dX_t = f(t, X_t)\,dt + \tau(t)\,\sigma(t)\,Q^{1/2}\,dB_t . 
\label{eq:effective_sde} 
\end{equation} 
\end{theorem} 

Theorem~\ref{thm:sde_limit} shows that, at fixed injection strength, the driver enters the limiting SDE only through its long-run covariance $Q$. Thus all other source details are averaged out asymptotically. At finite $N$, however, the sampler sees the Bartlett-windowed covariance \(Q_N=N^{-1}\operatorname{Cov}(\sum_{k=1}^N \xi_k)\) rather than $Q$. This distinction is negligible only when the driver autocorrelation scale, denoted by the integrated autocorrelation time $\tau_{\mathrm{ACF}}$ (Remark~\ref{rem:QN}), is short relative to the available step budget. Otherwise, $Q_N$ may remain far from $Q$ and the effective SDE may not yet describe the low-NFE regime.

Finite-step behavior is also affected by the coboundary remainder. The condition $\max_{j\le NT}\|\chi(y_j)\|=o_{\Prob}(\sqrt N)$ controls this remainder rather than the diffusion coefficient itself, so drivers with the same asymptotic covariance may still behave differently at finite step budget.
\begin{theorem}[Finite-Step Error Bound]
\label{thm:error_bound}
Under Assumptions~\ref{ass:backbone}--\ref{ass:bounded}, any clipped trajectory of the corrected sampler in Equation~\eqref{eq:fastslow} satisfies
\begin{equation}
\sup_{t \leq T}\norm{X^{(N)}(t)-X^{\mathrm{proxy}}(t)}
\le C_T\!\left(h^\alpha A_N+\sup_{t\le T}\norm{R_N(t)}+\sup_{t\le T}\norm{C_N(t)}\right),
\label{eq:error_bound}
\end{equation}
where \(A_N=1+h\sum_{j=0}^{\lfloor NT\rfloor-1}\|x_j\|=O_{\Prob}(1)\), \(\alpha\) is the backbone consistency order, and \(C_T\) is a finite-horizon stability constant. Here \(X^{\mathrm{proxy}}\) is
the unclipped martingale proxy, \(R_N\) is the coboundary remainder, and \(C_N\)
is the cumulative clipping error. The constants \(C_a\) and \(C_{\TV}\) bound
the magnitude and total variation of the coefficient sequence. Under the
additional condition \(C_\chi<\infty\),
\[
\sup_{t\le T}\|R_N(t)\|\le\frac{(2C_a+C_{\TV})C_\chi}{\sqrt{N}}=O(N^{-1/2}).
\]
\end{theorem}

Theorem~\ref{thm:error_bound} separates the finite-step deviation from the martingale proxy into backbone discretization, coboundary remainder, and clipping. The driver-dependent term is \(R_N\), which is controlled by the Poisson solution norm, so equal limiting covariance \(Q\) does not imply equal low-NFE behavior.

\begin{corollary}[Bounded-\(\chi\) Condition]
\label{cor:bounded_chi_main}
Under the conditions of Theorems~\ref{thm:sde_limit} and
\ref{thm:error_bound}, if \(C_\chi<\infty\),
then
\[
\max_{j\le NT}\|\chi(y_j)\| \le C_\chi = o(\sqrt N),
\qquad
\sup_{t\le T}\|R_N(t)\|
\le
\frac{(2C_a+C_{\TV})C_\chi}{\sqrt N}.
\]
Hence the effective SDE limit and the \(O(N^{-1/2})\) finite-step control hold
simultaneously.
\end{corollary}

Corollary~\ref{cor:bounded_chi_main} makes \(C_\chi<\infty\) a structural
eligibility condition. Gaussian injection, with \(C_\chi=\infty\), lies
outside this uniform guarantee. It can still improve sampling, and finite-moment or probabilistic remainder bounds may apply.
This eligibility condition does not rank drivers that pass it. For driver comparison, we use a backward-Kolmogorov expansion of the martingale proxy to obtain the following benefit decomposition.

\begin{proposition}[Benefit Decomposition]
\label{prop:benefit_main}
Under the regularity and moment conditions of Proposition~\ref{prop:benefit_master},
the expected gain in an observable $\Psi\colon\mathbb R^d\to\mathbb R$ over the ODE baseline decomposes as
\begin{equation}
\Delta_\Psi(\ell,N)
=
\mathcal{G}_\Psi(Q_\ell)
+
\mathcal{R}^{(2)}_\Psi(\ell,N)
+
\mathcal{E}_\Psi(\ell,N),
\label{eq:benefit_main}
\end{equation}
where \(\mathcal{G}_\Psi(Q_\ell)\) is the leading diffusion gain and
\(\mathcal{R}^{(2)}_\Psi(\ell,N)\) collects the nonlinear diffusion remainder and finite-step proxy correction.
\(\mathcal{E}_\Psi(\ell,N)\) is a finite-step error term controlled by the
coboundary remainder. In the bounded-\(\chi\) case, the dominant
driver-specific part of this error is \(O(C_{\chi,\ell}/\sqrt N)\). The full
budget, including the unbounded-\(\chi\) case, is given in
Appendix~\ref{sec:benefit_decomposition}.
\end{proposition}
In particular, the decomposition shows that driver selection is governed by
two quantities, the asymptotic covariance \(Q_\ell\) and the finite-step
coboundary cost. Since the curvature operator is task- and backbone-dependent,
we use \(\operatorname{tr}(Q_{N,\ell})\) as a task-agnostic proxy for diffusion
strength in experiments. The eligibility criterion below uses
\(C_{\chi,\ell}<\infty\) as a uniform sufficient condition for controlling the
coboundary cost.

\subsection{The Favorable Regime and Design Criteria}
\label{sec:regime}

\textbf{The favorable regime.}
By Proposition~\ref{prop:benefit_main} and the bound $|\mathcal{E}_\Psi(\ell,N)|\le \eta_\ell(N)$, we have
\begin{equation}
\Delta_\Psi(\ell,N)
\ge
\mathcal{G}_\Psi(Q_\ell)
+
\mathcal{R}^{(2)}_\Psi(\ell,N)
-
\eta_\ell(N).
\label{eq:lower_bound}
\end{equation}
We say that driver~$\ell$ operates in the favorable regime when
\begin{equation}
\mathcal{G}_\Psi(Q_\ell) + \mathcal{R}^{(2)}_\Psi(\ell,N) > \eta_\ell(N),
\label{eq:favorable_condition}
\end{equation}
which is a sufficient condition for improvement over the ODE baseline, whose structure depends on the asymptotic covariance \(Q_\ell\), the finite-step remainder, and the step budget \(N\). More concretely, it yields the following implications.

\begin{enumerate}[nosep,leftmargin=1.5em]
\item \emph{Directional gain.}
The relevant leading coordinate is
\(\operatorname{tr}(H_{\Psi}Q_\ell)\), not \(Q_\ell\) alone.

\item \emph{Degenerate diffusion.}
If \(Q_\ell=0\), the leading diffusion gain vanishes. Higher-order and finite-step effects may still improve on ODE, so this condition excludes only the leading diffusion mechanism.

\item \emph{Finite-step control.}
At matched \(Q\), drivers differ through the finite-step error budget
\(\eta_\ell(N)\), whose explicit driver-dependent component is the coboundary
remainder. If \(C_{\chi,\ell}<\infty\), this cost is uniformly bounded by
\(\mathcal{K}_\Psi C_{\chi,\ell}/\sqrt N\).

\item \emph{Budget-dependent threshold.}
The gain must exceed a positive finite-step threshold, while the structural
cost decays as \(N^{-1/2}\) for uniformly bounded drivers. This lowers the structural threshold as NFE increases for the eligible class below.
\end{enumerate}
In this sense, the favorable regime is a budget-dependent band between the ODE
corner \(Q\simeq 0\), where there is little diffusion gain, and the uncontrolled
SDE corner, where the finite-step remainder is not uniformly controlled. For
drivers with bounded \(C_\chi\), the \(C_\chi/\sqrt N\) penalty shrinks as
\(N\) increases and the structural threshold decreases.
The remainder \(\mathcal{R}^{(2)}_\Psi\) can shift the boundary but its sign depends on task-specific cumulant-tensor contractions, so the coarse screening that follows uses only \(\mathcal{G}_\Psi\) and \(\eta_\ell\).

\textbf{Eligibility Criterion.}
A driver~\(\ell\) is eligible for the favorable regime if it satisfies\[
q_\ell := \operatorname{tr}(Q_{N,\ell}) > 0,
\qquad
C_{\chi,\ell}<\infty,
\qquad
\tau_{\mathrm{ACF},\ell}\ll N .
\]
The first condition rules out drivers with no effective finite-horizon diffusion
gain. The second ensures uniform finite-step control through
Theorem~\ref{thm:error_bound}. The third requires the driver to mix on a
timescale shorter than the available step budget, so that the finite-horizon
covariance \(Q_{N,\ell}\) is meaningful at the target NFE.  Shuffling a bounded stationary pool yields $\chi = v$ and $C_\chi < \infty$ (Appendix~\ref{app:chi_estimation}, Case~1).

\textbf{Ranking eligible drivers.}
\label{guide:ctrl_margin}
This screening criterion identifies eligible drivers but does not by itself
order them. For eligible drivers compared under the same injection protocol, we
rank candidates by the score
\begin{equation}
\mathcal{M}_\ell(N)
:=
\frac{\sqrt{q_\ell}}{C_{\chi,\ell}/\sqrt N}
=
\frac{\sqrt{q_\ell N}}{C_{\chi,\ell}}.
\label{eq:ctrl_margin}
\end{equation}
This compares the driver-level martingale fluctuation scale with the
coboundary scale controlled by Theorem~\ref{thm:error_bound}, and requires only
offline driver statistics. We use it as a coefficient-free ranking rule among
eligible drivers.

The score is invariant under scalar rescaling of the driver. Replacing $v$ by $cv$ multiplies $Q_N$ by $c^2$ and $C_\chi$ by $|c|$, leaving $\mathcal M$ unchanged. Thus the ranking rewards diffusion relative to temporal-correlation cost, while the injection schedule and ratio cap set the applied amplitude.

The ranking score uses diffusion magnitude through the trace. Writing $Q_{N,\ell}=q_\ell\widehat Q_{N,\ell}$ with $\operatorname{tr}(\widehat Q_{N,\ell})=1$ separates the scale $q_\ell$ from the directional factor $\operatorname{tr}(H_{\Psi}\widehat Q_{N,\ell})$. In FDS, the driver dimension is fixed at $m=3$, while the state dimension $d$ enters through the broadcast and stability constants. For $m=d$ centered i.i.d.\ coordinates with uniformly bounded support and nondegenerate variance, $C_\chi=O(\sqrt d)$ and $q=\Theta(d)$. Their scaling partly cancels in $\mathcal M$, but geometry remains relevant. Appendix~\ref{app:ctrl_margin} derives the corresponding score bound for bounded i.i.d.\ drivers.

Finite-step driver statistics enter through $\mathcal{R}^{(2)}_\Psi$, whose shape-dependent contributions involve task- and backbone-dependent derivatives (Remark~\ref{rem:edgeworth}). The empirical shape comparisons in Appendix~\ref{app:higher_order_shape} complement the second-order ranking.

\subsection{From Structural Criteria to FDS}
\label{sec:injection}

The screening and ranking criteria select shuffled-Lorenz (Table~\ref{tab:driver_proxy}). It combines nonzero finite-horizon diffusion, bounded $C_\chi$, short temporal memory, and the highest $\mathcal M$ among eligible drivers. FDS couples this driver to a single-pass ODE sampler through a gated, ratio-clipped correction. The construction follows the finite-step budget
\[
\Delta_\Psi(\ell,N)
\gtrsim
\underbrace{\mathcal{G}_\Psi(Q_{N,\ell})}_{\text{finite-horizon diffusion gain}}
-
\underbrace{\mathcal K_\Psi C_{\chi,\ell}/\sqrt N}_{\text{bounded-driver remainder}}
-
\underbrace{\eta_N^{\mathrm{disc}}}_{\text{ODE discretization}}
-
\underbrace{\eta_N^{\mathrm{clip}}}_{\text{protocol residual}} .
\]
The first two terms describe the driver contribution at the target NFE. The covariance $Q_{N,\ell}$ measures accumulated fluctuations, while $C_{\chi,\ell}/\sqrt N$ bounds the coboundary discrepancy from the martingale proxy. The remaining terms account for backbone discretization and clipping. Together, they motivate a driver that supplies useful diffusion with a controlled remainder, combined with an injection protocol that regulates the applied correction.

FDS implements this separation through a fixed driver and a scheduled injection. The driver determines $Q$, the scalar $\tau_k$ controls injection strength, and $\sigma(t_k)$ supplies the backbone noise scale and projection into the sampler state. Centering and RMS normalization prepare the projected signal. The gate restricts injection to the middle of the trajectory, and the ratio cap limits each kick relative to the ODE proposal. These operations are shared across driver comparisons. Algorithm~\ref{alg:tcs} gives the update, and Appendix~\ref{app:injection_protocol} analyzes the protocol.

The presets in Table~\ref{tab:hyperparams} specify $r_{\max}$ for each reported backbone and NFE, with ending cap $r_{\max}/2$. Transfer to a new setting retains the shuffled-Lorenz driver, preprocessing, gate $[0.3,0.7]$, $\tau_0=0.3$, and $\beta=0.01$. Only $r_{\max}$ is adapted through a local sweep around the nearest preset, using ODE as the reference. Driver screening is performed offline, so it adds no sampling-time search.

\section{Experiments}
\label{sec:experiments}

We evaluate whether FDS improves few-step sampling and whether driver properties explain the improvement. Our main comparisons use DiT-XL/2~\cite{peebles2023dit} on ImageNet-256 and EDM2-img64-s~\cite{karras2024edm2}, with DPM++ ODE and SDE as the deterministic and stochastic endpoints. We also compare with the official TADA~\cite{tada2025} implementation on EDM2. Transfer experiments use DDIM on DiT and Stable Diffusion v1.5 on MS-COCO, while UniPC~\cite{zhao2023unipc} tests compatibility with predictor-corrector updates. ImageNet results use 50k samples per seed and COCO results use 5k, each over five seeds. Full protocols and presets are in Appendices~\ref{app:method} and~\ref{app:experiments}.

\subsection{Sampling Quality at Low NFE}
\label{sec:exp_main}

\begin{figure}[ht]
\centering
\includegraphics[width=\linewidth]{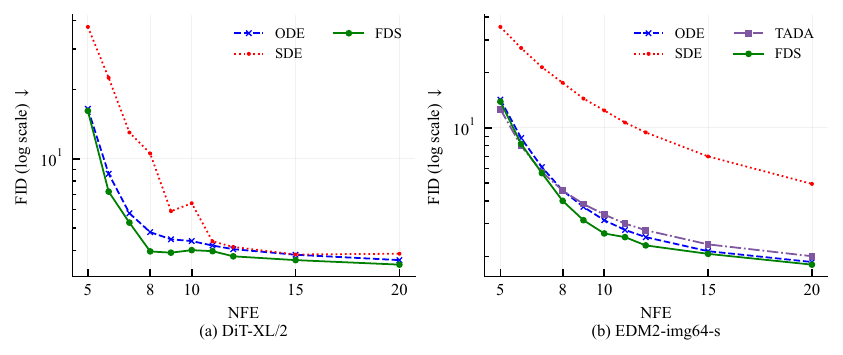}
\caption{Absolute FID on the complete reported NFE grid. Curves show five-seed means, with standard deviations in Tables~\ref{tab:main_full} and~\ref{tab:edm2_full}.}
\label{fig:absolute_fid}
\end{figure}

Figure~\ref{fig:absolute_fid} shows that FDS lowers FID relative to both ODE and SDE across the complete budget grid on DiT and EDM2. Against ODE, the reductions reach 17.5\% and 15.4\%, respectively, with averages of 8.8\% and 8.5\% over the ten budgets. On EDM2, FDS also outperforms TADA at eight of ten budgets. TADA leads at the two smallest budgets, while the additional NFE$=4$ comparison in Appendix~\ref{app:edm2} shows little benefit from FDS. The gains therefore emerge within a useful few-step range, with limited room for improvement at the extreme lower boundary.

\begin{figure}[ht]
  \centering
  \includegraphics[width=\linewidth]{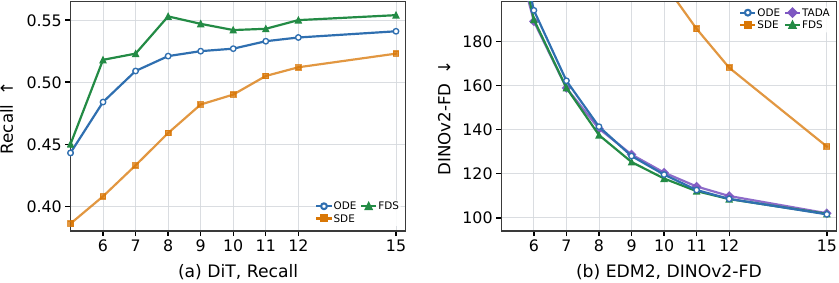}
  \caption{Low-NFE Recall on DiT (a) and DINOv2-FD on EDM2 (b). Curves show five-seed means. Off-scale DINOv2-FD values are clipped.}
  \label{fig:low_nfe_gain}
\end{figure}

The auxiliary metrics in Figure~\ref{fig:low_nfe_gain} distinguish coverage gains from metric-specific changes in sample quality. On DiT, FDS improves Recall alongside FID, whereas the low-NFE SDE endpoint degrades both. At NFE$=8$, the FDS improvement combines a 17.5\% FID reduction with a 0.032 Recall increase over ODE. On EDM2, the DINOv2-FD advantage fades at larger budgets even as FID remains lower, indicating that the two feature spaces respond differently to the correction. The curves also retain local variation, including the small DiT FID reversal around NFE$=10$.

\subsection{Transfer Across Models and Samplers}
\label{sec:exp_transfer}

Table~\ref{tab:transfer_summary} summarizes transfer beyond the main DPM++ image-generation setting. With DDIM on DiT, FDS improves FID and Recall, showing that the benefit is not confined to the DPM++ update. On text-conditioned SD v1.5, it also improves both metrics at NFE$=20$. COCO FID improves at all four tested budgets. These experiments extend the observed benefit across latent-space and pixel-space generation, a second deterministic sampler, and text conditioning.

\begin{table}[ht]
\centering
\caption{Representative transfer results over five seeds. DiT uses ImageNet-256 with 50k samples per seed, and SD v1.5 uses COCO-5k. Full results are in Tables~\ref{tab:dit_ddim}, \ref{tab:unipc_boundary}, and~\ref{tab:coco}.}
\label{tab:transfer_summary}
\small
\setlength{\tabcolsep}{5pt}
\begin{tabular}{llccc}
\toprule
Model / sampler & Method & NFE & FID $\downarrow$ & Recall $\uparrow$ \\
\midrule
DiT / DDIM & ODE & 10 & $6.25\pm0.05$ & $0.505\pm0.004$ \\
 & FDS & 10 & $\mathbf{5.70\pm0.05}$ & $\mathbf{0.517\pm0.004}$ \\
SD v1.5 / DPM++ & ODE & 20 & $24.60\pm0.19$ & $0.609\pm0.008$ \\
 & FDS & 20 & $\mathbf{23.09\pm0.22}$ & $\mathbf{0.636\pm0.009}$ \\
DiT / UniPC & ODE & 8 & $5.29\pm0.03$ & $0.514\pm0.004$ \\
 & FDS (post) & 8 & $5.29\pm0.03$ & $0.514\pm0.005$ \\
 & FDS (x0) & 8 & $5.29\pm0.03$ & $0.513\pm0.006$ \\
\bottomrule
\end{tabular}
\end{table}

UniPC provides a contrasting result. Both tested injection points leave FID and Recall essentially unchanged at NFE$=8$. The neutral response across both interfaces contrasts with the gains on DPM++ and DDIM, indicating that the interaction between the correction and the backbone update matters for transfer.

\subsection{Driver and Protocol Analysis}
\label{sec:exp_ablation}

\subsubsection{Driver Selection}

To examine why driver choice matters, we replace shuffled-Lorenz while holding the DPM++ backbone, NFE$=8$, and injection protocol fixed. Table~\ref{tab:ablation} spans weak periodic forcing, independent Gaussian noise, persistent AR(1), and sequential and shuffled chaotic drivers. These controls test the diffusion, finite-step control, and mixing conditions in Section~\ref{sec:regime}. Driver traces and autocorrelations are shown in Appendix~\ref{app:driver_visualization}.

\begin{table}[ht]
\centering
\caption{Driver ablation testing the screening and ranking predictions for DPM++ at NFE=8. Image metrics report mean$\pm$std over five seeds. A dagger marks a truncated $C_\chi$ diagnostic (Appendix~\ref{app:chi_estimation}). $\sqrt{q}$ denotes finite-horizon diffusion strength, with $q = \operatorname{tr}(Q_N)$. The Q-matched Gaussian is calibrated to match the FDS finite-horizon scale after the shared preprocessing. $\mathcal{M}$ is the ranking score in~\eqref{eq:ctrl_margin} and is reported only for eligible drivers.}
\label{tab:ablation}
\small
\setlength{\tabcolsep}{5.5pt}
\begin{tabular}{lcccccc}
\toprule
Driver & FID $\downarrow$ & Precision $\uparrow$ & Recall $\uparrow$ & $C_\chi$ & $\sqrt{q}$ & $\mathcal{M}$ \\
\midrule
ODE baseline & $4.79 \pm 0.04$ & $\mathbf{0.792 \pm 0.001}$ & $0.521 \pm 0.005$ & --- & --- & --- \\
Sine wave ($Q{=}0$) & $4.74 \pm 0.04$ & $\mathbf{0.792 \pm 0.001}$ & $0.521 \pm 0.002$ & $1.73$ & 0.05 & --- \\
AR(1) ($\rho{=}0.9$) & $5.24 \pm 0.02$ & $0.775 \pm 0.001$ & $0.530 \pm 0.002$ & $\infty$ & 4.30 & --- \\
Logistic map & $4.66 \pm 0.06$ & $0.791 \pm 0.001$ & $0.526 \pm 0.005$ & $155^\dagger$ & 0.71 & --- \\
Gaussian (i.i.d.) & $4.61 \pm 0.05$ & $0.791 \pm 0.001$ & $0.530 \pm 0.002$ & $\infty$ & 1.73 & --- \\
Q-matched Gaussian & $4.25 \pm 0.02$ & $0.788 \pm 0.001$ & $0.545 \pm 0.006$ & $\infty$ & 14.67 & --- \\
R\"{o}ssler (sequential) & $5.05 \pm 0.30$ & $0.778 \pm 0.012$ & $0.531 \pm 0.003$ & $1029^\dagger$ & 21.97 & --- \\
shuffled-R\"{o}ssler & $4.56 \pm 0.03$ & $0.790 \pm 0.001$ & $0.531 \pm 0.003$ & $22.75$ & 7.76 & $0.96$ \\
Lorenz & $4.33 \pm 0.03$ & $0.767 \pm 0.002$ & $\mathbf{0.565 \pm 0.001}$ & n.v.$^\ddagger$ & 41.33 & --- \\
FDS (shuffled-Lorenz) & $\mathbf{3.95 \pm 0.03}$ & $0.779 \pm 0.002$ & $0.553 \pm 0.003$ & $34.65$ & 14.67 & $\mathbf{1.20}$ \\
\bottomrule
\multicolumn{7}{l}{\footnotesize $^\ddagger$n.v. denotes not verified. Neumann series diverges under Euler discretization. See Remark~\ref{rem:lorenz_euler}.}
\end{tabular}
\end{table}

Table~\ref{tab:ablation} places the best FID in an intermediate regime. Weak periodic forcing stays close to ODE, while persistent AR(1) worsens quality. Shuffling improves FID for both chaotic sources, supporting the importance of temporal organization at low NFE. Within the eligible set, the score $\mathcal M$ follows the observed FID ordering and selects shuffled-Lorenz. Sequential Lorenz achieves higher Recall at lower Precision, revealing a different quality--coverage trade-off. The joint diffusion and finite-step-control landscape in Figure~\ref{fig:regime_landscape} summarizes these relationships across the tested drivers.

Matching diffusion strength improves Gaussian injection, but leaves a 0.30 FID gap to FDS under the shared protocol. The control therefore supports a role for driver properties beyond diffusion magnitude. The spatial-tiling control in Appendix~\ref{app:tiledgaussian} further separates projection structure from driver choice.

\subsubsection{Injection Protocol and Sensitivity}

The shared injection protocol makes these driver comparisons interpretable. All candidates undergo the same centering, normalization, gating, and relative clipping operations, constraining raw amplitude differences and large kicks. Table~\ref{tab:q_pipeline} tracks the signal through preprocessing. The Gaussian controls reach similar post-clipping scales but differ in FID, while FDS achieves the lowest FID with a smaller measured correction scale. Thus the common protocol controls injection strength without making driver behavior identical. Covariance geometry, temporal persistence, and distributional shape remain relevant to the comparison. Appendix~\ref{app:injection_protocol} gives the full diagnostics and relates the applied correction to the clipping residual $C_N$ in the finite-step analysis.

\begin{table}[ht]
  \centering
\caption{Representative preprocessing diagnostics for DPM++ at NFE=8. The scale columns are empirical protocol diagnostics, not the finite-horizon \(\sqrt q\). \(c_{0.999}^{\mathrm{norm}}\) is the 99.9th percentile after normalization.}
  \label{tab:q_pipeline}
  \small
  \setlength{\tabcolsep}{4pt}
  \begin{tabular}{@{}lrrrrr@{}}
    \toprule
    Driver & $s_{\mathrm{raw}}$ & $s_{\mathrm{norm}}$ & $s_{\mathrm{clip}}$ & $c_{0.999}^{\mathrm{norm}}$ & FID \\
    \midrule
    Gaussian (i.i.d.) & 1.73 & 1.73 & 0.076 & 5.14 & 4.61 \\
    AR(1) ($\rho{=}0.9$) & 1.73 & 1.73 & 0.076 & 5.08 & 5.24 \\
    Q-matched Gaussian & 14.68 & 1.73 & 0.076 & 5.27 & 4.25 \\
    FDS (shuf-Lorenz) & 14.67 & 1.03 & 0.045 & 2.92 & 3.95 \\
    \bottomrule
  \end{tabular}
\end{table}

The same protocol also provides practical control over the favorable regime. Table~\ref{tab:protocol_sensitivity} varies the gate and ratio cap with the driver fixed. Widening the injection window increases Recall but reduces Precision and worsens FID. A narrower window shifts the balance toward Precision, while the middle window achieves the best FID. The cap sweep shows a shallow minimum followed by rapid degradation as the allowed correction grows. These trends motivate mid-trajectory injection with a moderate cap. Across backbones, we retain the gate and driver preprocessing and adapt the cap to the model and budget using the presets in Table~\ref{tab:hyperparams}.

\begin{table}[ht]
\centering
\caption{Protocol sensitivity on DiT-XL/2 with DPM++ at NFE$=8$ (5k samples, one seed). Shading marks the selected settings. Full sweep in Table~\ref{tab:sensitivity}.}
\label{tab:protocol_sensitivity}
\small
\begin{tabular}{ccccc}
\toprule
Parameter & Value & FID $\downarrow$ & Precision $\uparrow$ & Recall $\uparrow$ \\
\midrule
\multirow{3}{*}{Gate window}
& $[0.2,0.8]$ & 13.13 & 0.661 & 0.761 \\
& \cellcolor{gray!15}$[0.3,0.7]$ & \cellcolor{gray!15}10.17 & \cellcolor{gray!15}0.766 & \cellcolor{gray!15}0.734 \\
& $[0.4,0.6]$ & 10.33 & 0.792 & 0.710 \\
\midrule
\multirow{4}{*}{$r_{\max}$}
& 0.01 & 10.39 & --- & --- \\
& 0.06 & 10.17 & --- & --- \\
& \cellcolor{gray!15}0.09 & \cellcolor{gray!15}10.17 & \cellcolor{gray!15}--- & \cellcolor{gray!15}--- \\
& 0.15 & 18.26 & --- & --- \\
\bottomrule
\end{tabular}
\end{table}

\subsubsection{Temporal Persistence and Sampling Budget}

\begin{figure}[ht]
\centering
\includegraphics[width=1\linewidth]{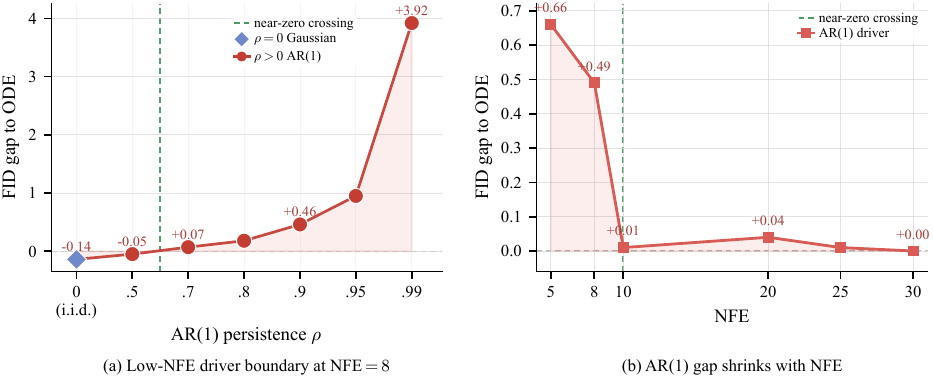}
\caption{Stress test of the eligibility boundary. AR(1) is a Gaussian driver with tunable temporal persistence, and large \(\rho\) makes \(\tau_{\mathrm{ACF}}\) too large for low-NFE eligibility. The \(\rho=0\) point is the i.i.d.\ Gaussian endpoint of the same family. }
\label{fig:regime_boundary}
\end{figure}

The AR(1) sweep isolates temporal persistence within one driver family (Figure~\ref{fig:regime_boundary}). Increasing persistence harms FID at low NFE, while increasing the sampling budget reduces the gap for a fixed persistent driver. This interaction between memory and budget supports the finite-step mixing requirement and complements the cross-driver ablation.

\section{Discussion and Conclusion}
\label{sec:discussion}

FDS establishes driver design as an effective route to better few-step diffusion sampling. The fast--slow decomposition separates the diffusion supplied by a driver from the finite-step cost of its temporal structure. This distinction turns the favorable regime between ODE and SDE into concrete screening and injection rules. Shuffled-Lorenz instantiates these rules and delivers substantial quality gains across backbones at fixed sampling budgets. The central implication is that the source and temporal organization of stochasticity are sampling design variables alongside its amplitude. Matching these properties to the available budget provides a basis for further sampler development, including richer driver geometries and extensions to distilled models.

\begin{ack}
This work was supported by the Shanghai Jiao Tong University ``AI+'' Reform Demonstration Project ``Statistics and Intelligent Data Science.''
The authors declare no competing interests.
\end{ack}

{
\bibliographystyle{unsrtnat}
\bibliography{reference}
}

\appendix
\setlength{\parskip}{5.5pt}
\setlength{\floatsep}{6pt plus 2pt minus 2pt}
\setlength{\textfloatsep}{8pt plus 2pt minus 2pt}
\setlength{\intextsep}{6pt plus 2pt minus 2pt}
\setcounter{topnumber}{5}
\setcounter{bottomnumber}{3}
\setcounter{totalnumber}{8}
\renewcommand{\topfraction}{0.95}
\renewcommand{\bottomfraction}{0.85}
\renewcommand{\textfraction}{0.05}
\renewcommand{\floatpagefraction}{0.75}

\section{Theoretical Foundations}
\label{app:theory}
The proofs below establish the sampling limits and finite-step bounds. Driver-specific calculations connect these results to the candidates used in FDS.

\subsection{System Model and Assumptions}
\label{app:system_model}

We recall the corrected sampling system introduced in the main text:
\begin{equation}
x_{k+1}=\Phi_k(x_k)+u_k,\quad
u_k=\sqrt{h}\,\tau_k\,\sigma(t_k)\,\xi_k,\quad
y_{k+1}\sim K(y_k,\cdot),\ \xi_k=v(y_k),
\end{equation}
with the same notation as before. In the Lorenz case, \(m=3\) and \(v(y)=y-\bar y\). For theoretical convenience, the broadcast operator \(\Pi:\R^3\to\R^d\) is absorbed into \(\sigma(t_k)\).

Throughout the appendix, we reserve $v(\cdot)$ for the noise driver map and use $w \in \mathbb{S}^{d-1}$ for unit directions.

Now we impose five assumptions, which fall into two groups.  Assumptions~\ref{ass:backbone}, \ref{ass:schedule}, and~\ref{ass:bounded} are standard regularity conditions ensuring that the backbone sampler and the corrected trajectory are well behaved over a finite horizon. Assumptions~\ref{ass:poisson} and~\ref{ass:fclt} are the substantive driver conditions that enable the martingale--coboundary decomposition and identify the effective diffusion coefficient in the limiting SDE.

\begin{assumption}[Backbone consistency and stability]
\label{ass:backbone}
There exist a drift field $f:[0,T]\times\R^d\to\R^d$ and constants $L,C_r>0$ and $0<\alpha\le1$ such that, for all $k$ and all $x,x'\in\R^d$,
\begin{align}
\Phi_k(x) &= x + hf(t_k,x) + r_k(x), \label{eq:backbone_exp}\\
\|r_k(x)\| &\le C_r h^{1+\alpha}(1+\|x\|), \label{eq:rk_bound}\\
\|f(t,x)-f(t,x')\| &\le L\|x-x'\|. \label{eq:f_lip}
\end{align}
Assume also $\|f(t,x)-f(s,x)\|\le L|t-s|(1+\|x\|)$.

\end{assumption}

\begin{assumption}[Poisson solvability]
\label{ass:poisson}
Let $\mu$ be the invariant measure of $K$, and assume $y_0\sim\mu$.
Assume $\int v\,d\mu=0$.
There exists a Banach space $\mathcal{H}\subset L^2(\mu;\R^m)$ such that $v\in\mathcal{H}$, 
the operator $(I-K)$ is invertible on the subspace of zero-mean functions in $\mathcal{H}$, 
and its inverse is bounded:
\[
\|\chi\|_{\mathcal{H}}\le C_P\|v\|_{\mathcal{H}},
\qquad \chi:=(I-K)^{-1}v.
\]
\end{assumption}

\begin{assumption}[Functional central limit theorem]
\label{ass:fclt}
There exists $Q\succeq 0$ such that
\[
\frac{1}{\sqrt{n}}\sum_{j=0}^{\lfloor nt\rfloor-1}\Delta M_{j+1}
\Rightarrow Q^{1/2}B(t)
\quad\text{in }\mathcal{D}([0,T];\R^m),
\]
where $\Delta M_{k+1}:=\chi(y_{k+1})-K\chi(y_k)$ and $B$ is an $m$-dimensional standard Brownian motion.
\end{assumption}

\begin{assumption}[Schedule regularity]
\label{ass:schedule}
Let $a_k:=\tau_k\sigma(t_k)\in\R^{d\times m}$. 
There exist constants $C_\sigma,C_a,C_{\TV}>0$ such that
\[
\sup_{t\in[0,T]}\|\sigma(t)\|\le C_\sigma,\quad
\max_{0\le k\le NT}\|a_k\|\le C_a,\quad
\sum_{k=1}^{\lfloor NT\rfloor}\|a_k-a_{k-1}\|\le C_{\TV}.
\]
Here \(C_{\TV}\) is the total-variation bound for the coefficient sequence.
\end{assumption}

\begin{assumption}[Finite-window boundedness]
\label{ass:bounded}
For any fixed $T>0$, 
\[
\sup_{0\le k\le NT}\|x_k\|=O_{\Prob}(1).
\]
\end{assumption}
\subsection{Technical Lemmas}
\label{app:key_lemmas}

The Poisson equation separates the accumulated injection into a martingale and a coboundary. The latter remains controllable under a varying injection schedule through Abel summation.

\begin{lemma}[Martingale--coboundary decomposition]
\label{lem:mcd}
Under Assumption~\ref{ass:poisson},
\begin{equation}
\label{eq:mcd}
\xi_k=\Delta M_{k+1}+\chi(y_k)-\chi(y_{k+1}),
\end{equation}
where
\[
\Delta M_{k+1}:=\chi(y_{k+1})-K\chi(y_k),\qquad
\E[\Delta M_{k+1}\mid\mathcal F_k]=0,
\]
with $\mathcal{F}_k:=\sigma(y_0,\ldots,y_k)$.
If $\chi\in L^2(\mu)$, then $\E\|\Delta M_{k+1}\|^2<\infty$.
\end{lemma}

\begin{proof}
The identity follows by adding and subtracting $\chi(y_{k+1})$ in $v(y_k)=\chi(y_k)-K\chi(y_k)$. The Markov property gives $K\chi(y_k)=\E[\chi(y_{k+1})\mid\mathcal F_k]$, so $\Delta M_{k+1}$ is a martingale difference. Square integrability follows from stationarity and the $L^2$ contraction of conditional expectation.
\end{proof}

\begin{proposition}[Pre-limit residual decomposition]
\label{prop:preasymp}
Under Assumptions~\ref{ass:poisson} and~\ref{ass:schedule},
\begin{equation}
\label{eq:preasymp_decomp}
\sum_{j=0}^{\lfloor Nt\rfloor-1}u_j=M_N(t)+R_N(t),
\end{equation}
where
\[
M_N(t):=\frac{1}{\sqrt N}\sum_{j=0}^{\lfloor Nt\rfloor-1}a_j\Delta M_{j+1},\qquad
R_N(t):=\frac{1}{\sqrt N}\sum_{j=0}^{\lfloor Nt\rfloor-1}a_j\bigl(\chi(y_j)-\chi(y_{j+1})\bigr),
\]
and
\begin{equation}
\label{eq:Rn_bound}
\sup_{t\le T}\|R_N(t)\|
\le
\frac{2C_a+C_{\TV}}{\sqrt N}\max_{j\le NT}\|\chi(y_j)\|.
\end{equation}
\end{proposition}

\begin{proof}
Summing~\eqref{eq:mcd} with weights $a_j/\sqrt N$ gives~\eqref{eq:preasymp_decomp}. For $1\le n\le\lfloor NT\rfloor$, Abel summation yields
\[
\sqrt N R_N(n/N)
=a_0\chi(y_0)-a_{n-1}\chi(y_n)
+\sum_{j=1}^{n-1}(a_j-a_{j-1})\chi(y_j).
\]
The two endpoint terms contribute $2C_a$, and the interior terms contribute $C_{\TV}$, giving~\eqref{eq:Rn_bound}. Thus the remainder depends on the total variation of the injection schedule rather than the number of active steps.
\end{proof}

\begin{corollary}[Rate under bounded Poisson solution]
\label{cor:bounded_chi}
If
\[
C_\chi:=\sup_{y\in\mathsf Y}\|\chi(y)\|<\infty,
\]
then
\[
\sup_{t\le T}\|R_N(t)\|
\le
\frac{(2C_a+C_{\TV})C_\chi}{\sqrt N}\to 0.
\]
\end{corollary}

\begin{lemma}[Variable-coefficient martingale sum limit]
\label{lem:vcm}
Under Assumptions~\ref{ass:fclt} and~\ref{ass:schedule}, if $\tau_{\lfloor Nt\rfloor}\to\tau(t)$ for almost every $t$, then
\begin{equation}
\label{eq:vcm_limit}
\frac{1}{\sqrt N}\sum_{j=0}^{\lfloor Nt\rfloor-1}a_j\Delta M_{j+1}
\Rightarrow
\int_0^t \tau(s)\sigma(s)Q^{1/2}\,dB_s
\quad\text{in }\mathcal D([0,T];\R^d).
\end{equation}
\end{lemma}

\begin{proof}
Write $S_N(t)=N^{-1/2}\sum_{j=0}^{\lfloor Nt\rfloor-1}\Delta M_{j+1}$ and set $a_N(s)=a_j$ on $(j/N,(j+1)/N]$. The weighted sum is $\int_0^t a_N\,dS_N$. Assumption~\ref{ass:fclt} gives $S_N\Rightarrow Q^{1/2}B$, while Assumption~\ref{ass:schedule} gives uniformly bounded variation and $L^1$ convergence of $a_N$ to $\tau\sigma$. On a Skorokhod representation, convergence to the continuous Brownian limit is uniform~\cite{jacod2003limit}. Discrete integration by parts then passes the deterministic weights to the limit using their uniform variation bound and $L^1$ convergence.
\end{proof}

\subsection{Main Theorems}
\label{app:main_theorems}

\subsubsection*{Proof of Theorem~\ref{thm:ode_recovery} (ODE Recovery)}

\begin{proof}
By stationarity and $v\in L^2(\mu)$, the average $N^{-1}\sum_{j=0}^{\lfloor NT\rfloor-1}\|\xi_j\|$ is $O_{\Prob}(1)$. Hence
\[
\sum_{j=0}^{\lfloor NT\rfloor-1}\|u_j\|
\le C_\sigma\sqrt N\max_{0\le j<\lfloor NT\rfloor}|\tau_j|
\left(\frac1N\sum_{j=0}^{\lfloor NT\rfloor-1}\|\xi_j\|\right)
=o_{\Prob}(1).
\]
The consistency and stability assumptions then give, by discrete Gr\"onwall,
\[
\max_{k\le NT}\|x_k-X(t_k)\|
\le O_{\Prob}(h^\alpha)
+C_T\sum_{j=0}^{\lfloor NT\rfloor-1}\|u_j\|
\xtoP0.
\]
Continuity of the ODE solution extends this convergence to the piecewise-constant interpolation.
\end{proof}

\subsubsection*{Proof of Theorem~\ref{thm:sde_limit} (Effective SDE Limit)}

\begin{proof}
Proposition~\ref{prop:preasymp} and the maximum condition on $\chi$ give $\sup_{t\le T}\|R_N(t)\|\xtoP0$. Lemma~\ref{lem:vcm} identifies the limit of $M_N$. Summing the sampler recursion gives
\[
X^{(N)}(t)
=x_0+\sum_{j=0}^{\lfloor Nt\rfloor-1}h f(t_j,x_j)
+M_N(t)+R_N(t)+\varepsilon_N(t),
\]
where $\sup_{t\le T}\|\varepsilon_N(t)\|=O_{\Prob}(h^\alpha)$ by Assumptions~\ref{ass:backbone} and~\ref{ass:bounded}. The limiting additive forcing has continuous paths. Lipschitz stability of the integral equation therefore gives convergence to the unique solution of
\[
X_t=x_0+\int_0^t f(s,X_s)\,ds
+\int_0^t\tau(s)\sigma(s)Q^{1/2}\,dB_s,
\]
which is~\eqref{eq:effective_sde}.
\end{proof}

\begin{remark}[Finite-horizon covariance $Q_N$]
\label{rem:QN}
The proof uses the asymptotic covariance $Q$, but at finite NFE the sampler sees the Bartlett-windowed covariance
\[
Q_N := \frac{1}{N}\operatorname{Cov}(S_N^\xi)
     = \sum_{l=-(N-1)}^{N-1}\!\Bigl(1-\tfrac{|l|}{N}\Bigr)\,C(l),
\]
where $S_N^\xi = \sum_{k=1}^N \xi_k$, $C(l)=\operatorname{Cov}(\xi_0,\xi_l)$ for $l\ge0$, and $C(-l)=C(l)^\top$. The rate $Q_N \to Q$ is controlled by the integrated autocorrelation time $\tau_{\mathrm{ACF}}$. When $\tau_{\mathrm{ACF}} \ll N$, the autocovariance decays before the Bartlett window truncates, so $Q_N \approx Q$. For persistent positive correlations with $\tau_{\mathrm{ACF}} \gtrsim N$, truncation can substantially reduce $Q_N$ relative to $Q$~\cite{percival2020spectral,kipnis1986central}. This is the theoretical basis for Condition~(iii) of the eligibility criterion ($\tau_{\mathrm{ACF}} \ll N$), which ensures that $Q_N$ is representative of $Q$ at the available step budget.
\end{remark}

\subsubsection*{Proof of Theorem~\ref{thm:error_bound} (Finite-Step Error Bound)}

The clipped corrected system replaces $u_k$ by $\widetilde u_k := u_k\,\min(1,\, \gamma_k\|s_k\|/\|u_k\|)$ (with $\widetilde u_k=0$ when $u_k=0$) for a bounded reference signal $s_k$, so that $\|\widetilde u_k\| \le \gamma_k\|s_k\|$. In FDS, $s_k=x_{k+1}^{\mathrm{ode}}$ and $\gamma_k=r_{\mathrm{eff}}(k)$. The clipping residual is $c_k := u_k - \widetilde u_k$, and $C_N(t) := \sum_{j=0}^{\lfloor Nt\rfloor-1} c_j$ is the cumulative clipping error.

\begin{definition}[Proxy trajectory ($X^{\mathrm{proxy}}$ in the main text)]
\label{def:proxy}
Define
\[
\bar x_{k+1}
=
\bar x_k+h f(t_k,\bar x_k)+\frac1{\sqrt N}a_k\Delta M_{k+1},
\qquad
\bar x_0=x_0.
\]
\end{definition}

\begin{proof}
Couple the corrected sampler and the proxy through the same driver and initial state. With $e_k=x_k-\bar x_k$, summing their difference gives the exact identity
\[
e_n=h\sum_{j=0}^{n-1}\bigl(f(t_j,x_j)-f(t_j,\bar x_j)\bigr)
+\sum_{j=0}^{n-1}r_j(x_j)+R_N(n/N)-C_N(n/N).
\]
Keeping $R_N$ and $C_N$ as signed cumulative terms preserves the cancellation in the driver decomposition. Taking norms before summing would instead introduce the sum of individual kick magnitudes and lose the $N^{-1/2}$ coboundary scale.

For $A_N=1+h\sum_{j=0}^{\lfloor NT\rfloor-1}\|x_j\|$, consistency bounds the accumulated solver residual by $C_r(T+1)h^\alpha A_N$. Lipschitz continuity of $f$ and discrete Gr\"onwall now yield
\[
\max_{k\le NT}\|e_k\|
\le C_T\left(h^\alpha A_N
+\sup_{t\le T}\|R_N(t)\|
+\sup_{t\le T}\|C_N(t)\|\right).
\]
Assumption~\ref{ass:bounded} gives $A_N=O_{\Prob}(1)$, and Proposition~\ref{prop:preasymp} supplies the explicit driver bound. Under the ODE- or SDE-limit conditions, a vanishing cumulative clipping residual therefore preserves the corresponding limit.
\end{proof}

\subsection{Benefit Decomposition and Distribution Distance Bounds}
\label{sec:benefit_decomposition}

We separate the finite-step sampler from its martingale proxy, then expand the effective diffusion around the ODE. Let $f$ be continuous in time with bounded spatial derivatives through order four, let $\Psi\in C_b^4(\mathbb R^d)$, and let $\tau\sigma$ be bounded. These conditions give bounded spatial derivatives through order four for the backward transport solution. For the expectation bounds, assume $\sup_N\mathbb E[A_N]<\infty$ and absorb this moment bound into $C_T$.

\begin{proposition}[Benefit decomposition]
\label{prop:benefit_master}
Let $\Psi:\mathbb{R}^d \to \mathbb{R}$ be $L_\Psi$-Lipschitz, and define
\[
\Delta_\Psi(\ell,N)
:=
\mathbb{E}\!\left[\Psi\!\left(X_T^{(\ell,N)}\right)\right]
-
\mathbb{E}\!\left[\Psi\!\left(X_T^{\mathrm{ODE}}\right)\right].
\]
Under the conditions of Theorem~\ref{thm:sde_limit}, the regularity and moment conditions above, and
\[
\mathbb{E}\!\left[
\sup_{t\le T}\|R_N^{(\ell)}(t)\|
+
\sup_{t\le T}\|C_N^{(\ell)}(t)\|
\right]<\infty,
\]
\begin{equation}
\Delta_\Psi(\ell,N)
=
\mathcal{G}_\Psi(Q_\ell)
+
\mathcal{R}^{(2)}_\Psi(\ell,N)
+
\mathcal{E}_\Psi(\ell,N),
\label{eq:benefit_master}
\end{equation}
where
\begin{equation}
\mathcal{G}_\Psi(Q_\ell)
=
\frac{1}{2}
\int_0^T
\mathbb{E}\!\left[
\operatorname{tr}\!\left(
\tau(t)^2 \sigma(t) Q_\ell \sigma(t)^\top
\nabla^2 \varphi\!\left(t, X_t^{\mathrm{ODE}}\right)
\right)
\right] dt
\label{eq:benefit_gain}
\end{equation}
is the first-order diffusion contribution, $\varphi$ solves
\[
\partial_t \varphi + \mathcal{L}_t^0 \varphi = 0,
\qquad
\varphi(T,\cdot)=\Psi,
\]
$\mathcal{R}^{(2)}_\Psi(\ell,N)=\mathcal D_\Psi(Q_\ell)+\mathcal W_\Psi(\ell,N)$ combines the nonlinear diffusion remainder and the finite-step proxy correction, $\mathcal{L}_t^0\varphi := f(t,\cdot)\cdot\nabla\varphi$ is the ODE generator, and
\begin{equation}
\begin{aligned}
\left|\mathcal{E}_\Psi(\ell,N)\right|
&\le
L_\Psi C_T
\biggl[
h^\alpha
+
\mathbb{E}\!\left[
\sup_{t\le T}\|R_N^{(\ell)}(t)\|
\right]
\\
&\hspace{4.2em}
+
\mathbb{E}\!\left[
\sup_{t\le T}\left\|C_N^{(\ell)}(t)\right\|
\right]
\biggr].
\end{aligned}
\label{eq:benefit_error_bound}
\end{equation}
Equivalently, Proposition~\ref{prop:preasymp} gives the driver-level bound
\begin{equation}
\begin{aligned}
\left|\mathcal{E}_\Psi(\ell,N)\right|
&\le
L_\Psi C_T
\biggl[
h^\alpha
+
(2C_a+C_{\mathrm{TV}})B_{\chi,\ell}(N)
\\
&\hspace{4.2em}
+
\mathbb{E}\!\left[
\sup_{t\le T}\left\|C_N^{(\ell)}(t)\right\|
\right]
\biggr].
\end{aligned}
\label{eq:benefit_general_error_bound}
\end{equation}
where
\begin{equation}
\begin{aligned}
B_{\chi,\ell}(N)
&:=
\frac{1}{\sqrt N}
\mathbb{E}\!\left[
\max_{j\le NT}\|\chi_\ell(y_j)\|
\right].
\end{aligned}
\label{eq:benefit_bchi}
\end{equation}
\end{proposition}

\begin{proof}
Let $X^Q$ solve the effective SDE and let $\bar x$ be the martingale proxy, with the same initial law as the corrected sampler. Separate the two approximation steps by defining
\[
\begin{aligned}
\mathcal W_\Psi(\ell,N)
&=\mathbb E[\Psi(\bar x_{\lfloor NT\rfloor})]-\mathbb E[\Psi(X_T^Q)],\\
\mathcal D_\Psi(Q_\ell)
&=\mathbb E[\Psi(X_T^Q)]-\mathbb E[\Psi(X_T^{\mathrm{ODE}})]-\mathcal G_\Psi(Q_\ell).
\end{aligned}
\]
Then~\eqref{eq:benefit_master} holds with $\mathcal R^{(2)}_\Psi=\mathcal D_\Psi+\mathcal W_\Psi$ and $\mathcal E_\Psi=\mathbb E[\Psi(X_T^{(\ell,N)})-\Psi(\bar x_{\lfloor NT\rfloor})]$. Theorem~\ref{thm:error_bound} and the Lipschitz property of $\Psi$ give~\eqref{eq:benefit_error_bound}. Substituting~\eqref{eq:Rn_bound} gives~\eqref{eq:benefit_general_error_bound}.

To identify the diffusion contribution, write
\[
\mathcal A_t g(x)=\tfrac12\operatorname{tr}\!\left(
\tau(t)^2\sigma(t)Q_\ell\sigma(t)^\top\nabla^2g(x)\right),
\qquad g_t=\mathcal A_t\varphi(t,\cdot).
\]
It\^o's formula and the backward ODE equation give
\[
\mathbb E[\Psi(X_T^Q)]-\mathbb E[\Psi(X_T^{\mathrm{ODE}})]
=\int_0^T\mathbb E[g_t(X_t^Q)]\,dt.
\]
The same integral along $X^{\mathrm{ODE}}$ is $\mathcal G_\Psi(Q_\ell)$. Let $P^0_{s,t}$ denote transport along the ODE from time $s$ to $t$. Applying It\^o's formula to $P^0_{s,t}g_t(X_s^Q)$ yields
\[
\mathcal D_\Psi(Q_\ell)
=\int_0^T\int_0^t
\mathbb E\!\left[\mathcal A_s(P^0_{s,t}g_t)(X_s^Q)\right]ds\,dt.
\]
Each $\mathcal A$ contributes one factor of $Q_\ell$. The fourth-derivative bounds on $\varphi$ control the two derivatives of $g_t$ needed in this integral, giving $|\mathcal D_\Psi(Q_\ell)|\le C_{\Psi,T}\|Q_\ell\|^2$. The remaining term $\mathcal W_\Psi(\ell,N)$ tends to zero by proxy convergence and bounded continuity of $\Psi$. This separates the nonlinear diffusion effect from the finite-step law of the driver.
\end{proof}

\par\noindent\textbf{Directional gain and error budget.}
By the cyclicity of the trace, the first-order gain~\eqref{eq:benefit_gain} can be rewritten as
\begin{equation}
\mathcal{G}_\Psi(Q_\ell) = \operatorname{tr}(H_{\Psi}\,Q_\ell),
\label{eq:gain_trace}
\end{equation}
where
\begin{equation}
H_{\Psi}
:=
\frac{1}{2}\int_0^T \tau(t)^2\,
\mathbb{E}\!\left[
\sigma(t)^\top \nabla^2\varphi\!\left(t,X_t^{\mathrm{ODE}}\right)\sigma(t)
\right]dt
\;\in\;\mathbb{R}^{m\times m}
\label{eq:H_def}
\end{equation}
is the \emph{effective curvature operator}. It is symmetric but need not be positive definite. A sufficient condition for $H_{\Psi}\succ 0$ is that $\nabla^2\varphi(t,x)\succ 0$ on average along the ODE trajectory and $\sigma(t)$ has full column rank. The leading diffusion gain depends on the directional contraction $\operatorname{tr}(H_{\Psi}Q_\ell)$. Since $H_{\Psi}$ is task-dependent and not directly observable, $\operatorname{tr}(Q_{N,\ell})$ is used as a task-agnostic proxy in experiments.

The error bound in Proposition~\ref{prop:benefit_master} takes the compact form
\begin{equation}
|\mathcal E_\Psi(\ell,N)|\le\eta_\ell(N),
\label{eq:benefit_maintext}
\end{equation}
with
\begin{equation}
\eta_\ell(N)
:=
\mathcal{K}_\Psi B_{\chi,\ell}(N)
+
\eta_N^{\mathrm{disc}}
+
\eta_N^{\mathrm{clip}},
\label{eq:error_budget_app}
\end{equation}
with $\mathcal{K}_\Psi := L_\Psi C_T(2C_a+C_{\mathrm{TV}})$, $\eta_N^{\mathrm{disc}} := L_\Psi C_T h^\alpha$, and $\eta_N^{\mathrm{clip}} := L_\Psi C_T \mathbb{E}[\sup_{t\le T}\|C_N^{(\ell)}(t)\|]$. The three terms account for temporal correlation, backbone discretization, and clipping, respectively.

If $C_{\chi,\ell}:=\sup_y\|\chi_\ell(y)\|<\infty$, then
\[
B_{\chi,\ell}(N)\le \frac{C_{\chi,\ell}}{\sqrt N},
\]
so the general budget in~\eqref{eq:error_budget_app} reduces to the uniform screening bound used in the eligibility criterion. Drivers with $C_{\chi,\ell}=\infty$ remain covered by the decomposition whenever $B_{\chi,\ell}(N)$ is finite, but they do not receive this uniform driver-level bound.

A driver operates in the favorable regime when $\mathcal{G}_\Psi(Q_\ell) + \mathcal{R}^{(2)}_\Psi(\ell,N) > \eta_\ell(N)$, which is a sufficient condition for $\Delta_\Psi(\ell,N) > 0$. At $Q_\ell=0$, the leading diffusion gain vanishes, and any finite-step change relative to ODE is governed by the remaining terms in the decomposition. As $\|Q_\ell\|$ increases, the gain must clear the error budget before the higher-order remainder erodes it, giving a threshold band in diffusion strength.

\par\noindent\textbf{Finite-$N$ Driver-Shape Correction.}
\label{rem:edgeworth}
The proxy correction $\mathcal W_\Psi(\ell,N)$ captures the effect of finite-step driver statistics beyond the limiting covariance. For independent centered increments, a smooth weak expansion involves contractions of the third cumulant tensor with third derivatives at order $N^{-1/2}$. At order $N^{-1}$, fourth cumulants and products of third cumulants enter with higher derivatives. For dependent drivers, the corresponding quantities involve joint cumulants across time. These contractions depend on the observable and backbone, so marginal kurtosis alone does not determine their sign. The controlled shape comparisons in Appendix~\ref{app:higher_order_shape} examine this finite-step dependence empirically.

\par\noindent\textbf{Wasserstein-1 Sampling Bound.}
Let
\[
P_{\ell,N} := \mathrm{Law}\!\left(X_T^{(\ell,N)}\right),
\qquad
P^\star \text{ be the true data distribution.}
\]
Assume additionally that $C_{\chi,\ell}<\infty$, $P^\star$ has finite first moment, and $\{\|\bar x_{\lfloor NT\rfloor}\|\}_N$ is uniformly integrable. Then
\begin{equation}
W_1(P_{\ell,N},P^\star)
\le
\mathcal{F}(Q_\ell)
+
C_T
\left(
h^\alpha
+
\frac{(2C_a+C_{\mathrm{TV}})C_{\chi,\ell}}{\sqrt{N}}
+
\mathbb{E}\!\left[\sup_{t\le T}\left\|C_N^{(\ell)}(t)\right\|\right]
\right)
+
o_N(1),
\label{eq:w1_master}
\end{equation}
where
\[
\mathcal{F}(Q_\ell)
=
W_1\!\left(P_{\ell,\infty}^{\mathrm{eff}},P^\star\right)
\]
is the distance between the effective SDE output and the target distribution. The bound follows by the triangle inequality. The first term $W_1(P_{\ell,N}, P_{\ell,N}^{\mathrm{proxy}})$ is controlled by Theorem~\ref{thm:error_bound} via the natural coupling, and the second term $W_1(P_{\ell,N}^{\mathrm{proxy}}, P^\star)$ converges to $\mathcal{F}(Q_\ell)$ by weak convergence and uniform integrability of the first moments.

\subsection{Driver-Level Verification of Assumptions~\ref{ass:poisson}--\ref{ass:fclt}}
\label{app:sources}

Table~\ref{tab:driver_verify} summarizes the driver conditions through $Q$ and $C_\chi$.

\begin{table}[!htbp]
\centering
\caption{Representative drivers and their status with respect to Assumptions~\ref{ass:poisson}--\ref{ass:fclt}. Here $\chi$ denotes the Poisson solution, $C_\chi := \sup_y \|\chi(y)\|$, and $Q$ is the asymptotic covariance in the functional central limit theorem.}
\label{tab:driver_verify}
\small
\begin{tabular}{llllll}
\toprule
Driver & $\mu$ & $\chi(y)$ & $C_\chi$ & $Q$ & Main step \\
\midrule
Gaussian & $\mathcal{N}(0,I)$ & $y$ & $\infty$ & $I$ & Donsker \\
AR(1) ($\rho=0.9$) & $\mathcal{N}(0,I)$ & $\frac{y}{1-\rho}$ & $\infty$ & $19I$ & Geometric series \\
Sine & $\mathrm{Unif}[0,2\pi)^3$ & bounded & $<\infty$ & $0$ & Geometric series \\
Lorenz-Q Gaussian & $\mathcal{N}(0,Q_L)$ & $y$ & $\infty$ & $Q_L$ & Donsker \\
shuffled-Lorenz & Lorenz marginal & bounded & $<\infty$ & $Q_L^{\mathrm{red}}$ & Compact support \\
\bottomrule
\end{tabular}
\end{table}

\par\noindent\textbf{Gaussian and AR(1).}
For i.i.d.\ Gaussian noise with centered observable $v(y)=y$, the Poisson solution is $\chi(y)=y$, hence $C_\chi=\infty$ by unbounded support, and $Q=I$ by Donsker's theorem. For the Gaussian AR(1) chain,
\[
y_{k+1}=\rho y_k+\sqrt{1-\rho^2}\,\varepsilon_{k+1},
\]
one has $\chi(y)=\sum_{j\ge0}\rho^j y = y/(1-\rho)$, so again $C_\chi=\infty$, while
\[
Q=\Bigl(1+2\sum_{k\ge1}\rho^k\Bigr)I=\frac{1+\rho}{1-\rho}I=19I
\]
for $\rho=0.9$.

\par\noindent\textbf{Sine driver.}
For irrational torus rotations with observable $v(y)=(\sin y^{(1)},\sin y^{(2)},\sin y^{(3)})^\top$, the partial sums are uniformly bounded by a geometric-series argument. Hence $N^{-1/2}\sum_{k=0}^{N-1} v(y_k)\to 0$, so $Q=0$. The same bounded telescoping representation yields $C_\chi<\infty$.

\par\noindent\textbf{Lorenz-Q Gaussian control vs.\ shuffled-Lorenz.}
The Lorenz-Q Gaussian control is i.i.d.\ Gaussian with covariance $Q_L$, so $Q_{\mathrm{G}(Q_L)}=Q_L$ and $C_\chi=\infty$ by unbounded support. In contrast, shuffled-Lorenz samples i.i.d.\ from the stationary law of the Lorenz attractor. Its support is bounded, so $C_\chi<\infty$, and its asymptotic covariance is the reduced covariance $Q_{\mathrm{SL}}=Q_L^{\mathrm{red}}\succ0$.

\par\noindent\textbf{Sequential chaotic drivers.}
Statistical limit laws for deterministic dynamics use transfer-operator decompositions adapted to the invariant measure~\cite{gordin1969clt,baladi2000positive}. For Lorenz flows, the attractor and mixing results provide the continuous-time reference~\cite{tucker1999lorenz,araujo2015rapid}. Independent pool sampling instead gives the forward kernel $K(y,\cdot)=\mu(\cdot)$, for which $\chi=v$ directly. This is the kernel used by FDS.

\begin{remark}[Lorenz discretization gap]
\label{rem:lorenz_euler}
The Lorenz limit laws apply to the continuous-time flow and its Sinai--Ruelle--Bowen measure. Verification for the Euler map at $\Delta t=0.005$ additionally requires its invariant measure, Poisson equation, and long-run covariance. We use sequential Euler-Lorenz as an ablation driver, while FDS samples independently from the bounded pool and satisfies the i.i.d.\ conditions directly.
\end{remark}
The practical estimation and screening procedures are deferred to Appendix~\ref{app:method}.

\section{Practical Driver Selection and Method Details}
\label{app:method}

Driver selection uses offline statistics. The selected driver is then combined with the backbone-specific projection, injection schedule, and ratio cap specified below.
\subsection{Verifying and Estimating \texorpdfstring{$C_\chi$}{C\_chi}}
\label{app:chi_estimation}
The finite-step error bound (Theorem~\ref{thm:error_bound}) and the benefit decomposition (Equation~\ref{eq:benefit_master}) both depend on $C_\chi := \sup_{y\in\mathsf{Y}} \|\chi(y)\|$, the $L^\infty$ norm of the Poisson solution $\chi = (I-K)^{-1}v$.
Unlike $Q$, which is an $L^2(\mu)$ quantity estimable via ergodic averages, $C_\chi$ requires pointwise control over the entire state space and admits no universal estimator.
The verification strategy depends on the kernel type, namely i.i.d.\ (Case~1), stochastic non-i.i.d.\ (Case~2), or deterministic (Case~3).

\par\noindent\textbf{Case 1. I.i.d.\ kernels (shuffled drivers).}
If $K(y,\cdot) = \mu(\cdot)$ for all $y$, then $Kv = \mathbb{E}_\mu[v] = 0$, so $\chi(y) = v(y)$ and
\[
C_\chi = \sup_{y \in \mathsf{Y}} \|v(y)\| = \max_{\mathrm{pool}} \|y - \bar{y}\|.
\]
For shuffled-Lorenz and shuffled-R\"ossler, a single pass over the empirical pool gives this maximum exactly. Independent sampling gives $Q_N=\operatorname{Cov}_\mu(v)$ at every budget.

\par\noindent\textbf{Case 2. Stochastic non-i.i.d.\ kernels.}
For stochastic kernels where $K(y,\cdot)$ depends on $y$ and admits a transition density, two approaches are available.

If $\chi$ has a closed form, $C_\chi$ can be evaluated directly. For example, the AR(1) chain $y_{k+1} = \rho y_k + \sqrt{1-\rho^2}\,\varepsilon_{k+1}$ has $\chi(y) = y/(1-\rho)$, hence $C_\chi = \infty$ by unbounded support.

When no closed form is available, the standard route is Foster--Lyapunov drift analysis. If the kernel satisfies a geometric drift condition with Lyapunov function $W$ and a minorization condition on a small set, geometric ergodicity holds and $|\chi(y)| \leq \|\chi\|_W \cdot W(y)$ for a finite weighted norm $\|\chi\|_W$~\cite{glynn1996lyapunov,meyn2009markov}.
On compact state spaces this yields a finite $C_\chi$. On unbounded spaces the bound diverges, consistent with $C_\chi = \infty$ for Gaussian and AR(1) drivers.

\par\noindent\textbf{Case 3. Deterministic kernels.}
For $y_{k+1}=F(y_k)$, the forward operator is $Kg=g\circ F$. A solution of $(I-K)\chi=v$ gives the telescoping identity $v=\chi-\chi\circ F$, with zero forward martingale increment. A bounded solution therefore yields $Q=0$, as for the sine driver. Chaotic fluctuations with nonzero $Q$ are described by transfer-operator decompositions with a reverse filtration~\cite{gordin1969clt,baladi2000positive}. Their transfer operator $\mathcal L$ and Poisson solution are distinct from the forward $K$ and $\chi$ used here. Sequential chaotic drivers are characterized below by finite-window covariance and truncated forward sums, while shuffled drivers use the exact i.i.d.\ identity in Case~1.

\par\noindent\textbf{Numerical estimation (diagnostic).}
When the theoretical approaches above are unavailable, Algorithm~\ref{alg:chi_estimation} provides a truncated Neumann series diagnostic.
This does not constitute a proof of $C_\chi < \infty$. Convergence indicates good behavior over the explored range, while non-convergence may reflect either $C_\chi = \infty$ or slow convergence under the chosen discretization (Remark~\ref{rem:lorenz_euler}).

\begin{algorithm}[!htbp]
\caption{Numerical diagnostic for $C_\chi$}
\label{alg:chi_estimation}
\small
\textbf{Input.} Kernel $K$, truncation levels $\{J_n\}$ up to $J_{\max}$, burn-in length $N_{\mathrm{burn}} \ge 10\hat\tau_{\mathrm{mix}}$, pool size $N_{\mathrm{pool}}$, number of initial states $N_{\mathrm{init}}$.

\textbf{Output.} Diagnostic estimate of $C_\chi$.

\begin{enumerate}
    \item Set $M=1$ for deterministic kernels and $M=50$ for stochastic kernels.
    
    \item Run the driver for $N_{\mathrm{burn}}$ steps and discard the burn-in.
    
    \item Collect a pool $\{y^{(p)}\}_{p=1}^{N_{\mathrm{pool}}}$ and estimate
    \[
    \bar y=\frac{1}{N_{\mathrm{pool}}}\sum_{p=1}^{N_{\mathrm{pool}}} y^{(p)}.
    \]
    
    \item Define $v(y)=y-\bar y$ and sample initial states $\{y_0^{(i)}\}_{i=1}^{N_{\mathrm{init}}}$ from the pool.
    
    \item For each $J_n \le J_{\max}$, compute
    \[
    \hat\chi_{J_n}(y_0^{(i)})=\frac{1}{M}\sum_{m=1}^{M}\sum_{t=0}^{J_n-1} v\!\left(y_t^{(i,m)}\right),
    \]
    where $y_0^{(i,m)}=y_0^{(i)}$ and the $M$ continuations are independent when $K$ is stochastic.
    
    \item Set
    \[
    \widehat C_{\chi,J_n}=\max_{1 \le i \le N_{\mathrm{init}}}\|\hat\chi_{J_n}(y_0^{(i)})\|.
    \]
    
    \item If
    \[
    \frac{|\widehat C_{\chi,J_n}-\widehat C_{\chi,J_{n-1}}|}{\widehat C_{\chi,J_{n-1}}}<0.05
    \]
    for the first truncation level satisfying the inequality, return $\widehat C_{\chi,J_n}$.
    
    \item If no such $J_n$ is found by $J_{\max}$, return $\widehat C_{\chi,J_{\max}}$ as a provisional diagnostic value.
\end{enumerate}
\end{algorithm}
Table~\ref{tab:chi_values} summarizes the estimates used in this paper, computed with $N_{\mathrm{init}}=5{,}000$, $N_{\mathrm{pool}}=2\times 10^5$, and burn-in $10^4$.
\begin{table}[!htbp]
\centering
\caption{$C_\chi$ verification and estimates for the drivers used in this paper. The ``Path'' column indicates the verification strategy. A dagger marks the truncated diagnostic $\widehat C_{\chi,J}$ at the reported $J$.}
\label{tab:chi_values}
\footnotesize
\setlength{\tabcolsep}{3pt}
\begin{tabular}{@{}lllllc@{}}
\hline
Driver & Kernel & Support & Path & Status & $C_\chi$ \\
\hline
Shuffled-Lorenz (FDS) & i.i.d. & bounded & Case~1 & exact & 34.65 \\
Shuffled-R\"{o}ssler & i.i.d. & bounded & Case~1 & exact & 22.75 \\
Sine wave & deterministic & bounded & Telescoping & exact & 1.73 \\
R\"{o}ssler & deterministic & bounded & Numerical & not converged by $J=20000$ & $1029^\dagger$ \\
H\'{e}non map & deterministic & bounded & Numerical & not converged by $J=20000$ & $167^\dagger$ \\
Logistic map $(r=4)$ & deterministic & bounded & Numerical & not converged by $J=50000$ & $155^\dagger$ \\
Lorenz (sequential) & deterministic & bounded & Numerical & diverging$^\ddagger$ & --- \\
AR(1) $\rho=0.9$ & stochastic & unbounded & Case~2 & resolved analytically & $\infty$ \\
i.i.d.\ Gaussian & i.i.d. & unbounded & Case~1 & resolved analytically & $\infty$ \\
\hline
\multicolumn{6}{l}{\footnotesize $^\ddagger$Neumann series diverges under Euler discretization. Bounded support does not}\\
\multicolumn{6}{l}{\footnotesize guarantee $C_\chi<\infty$ for deterministic kernels (see Remark~\ref{rem:lorenz_euler}).}
\end{tabular}
\end{table}

\subsection{Empirical Driver Statistics}
\label{app:driver_stats}

The offline statistics in Table~\ref{tab:driver_proxy} are computed from $10^5$-step trajectories at target NFE$=8$. They combine finite-horizon diffusion strength, temporal persistence, and the $C_\chi$ values above. Marginal excess kurtosis describes the shape comparison in Appendix~\ref{app:higher_order_shape}.

\begin{table}[!htbp]
\centering
\caption{Driver proxy metrics computed from $10^5$-step trajectories. $q = \operatorname{tr}(Q_N)$ is the finite-horizon diffusion strength at NFE${}=8$. $C_\chi$ values follow Table~\ref{tab:chi_values}. A dagger marks a truncated diagnostic $\widehat C_{\chi,J}$. $\mathcal{M}$ is the final ranking score in Equation~\eqref{eq:ctrl_margin} and is reported only for eligible drivers.}
\label{tab:driver_proxy}
\small
\setlength{\tabcolsep}{3.2pt}
\begin{tabular}{lcccccccc}
\hline
Driver & $C_\chi$ & $\operatorname{rank}(Q)$ & $Q$ & $\sqrt{q}$ & $\tau_{\mathrm{ACF}}$ & $\gamma_2^{(\Pi)}$ & Eligible & $\mathcal{M}$ \\
\hline
Lorenz & n.v.$^\ddagger$ & 3 & $Q_L \succ 0$ & 41.33 & 164.5 & $-0.55$ & \ding{55} & --- \\
shuffled-Lorenz & 34.65 & 3 & $Q_L^{\mathrm{red}} \succ 0$ & 14.67 & 1.0 & $-0.55$ & \ding{51} & 1.20 \\
Gaussian & $\infty$ & 3 & $I$ & 1.73 & 1.0 & $0$ & \ding{55} & --- \\
Lorenz-Q Gaussian & $\infty$ & 3 & $Q_L \succ 0$ & 145.59 & 1.0 & $0$ & \ding{55} & --- \\
R\"ossler & $1029^\dagger$ & 3 & $Q_R \succ 0$ & 21.97 & 175.3 & $+0.63$ & \ding{55} & --- \\
shuffled-R\"ossler & 22.75 & 3 & $Q_R^{\mathrm{red}} \succ 0$ & 7.76 & 1.0 & $+0.63$ & \ding{51} & 0.96 \\
H\'enon & $167^\dagger$ & 2 & $Q_H \succ 0$ & 0.75 & 1.0 & --- & n.v. & --- \\
AR(1) $\rho = 0.9$ & $\infty$ & 3 & $19I$ & 4.30 & 19.5 & $0$ & \ding{55} & --- \\
Logistic map & $155^\dagger$ & 1 & $Q \succ 0$ & 0.71 & 1.0 & $-1.50$ & n.v. & --- \\
Sine & 1.73 & 0 & $0$ & 0.05 & 1.0 & --- & \ding{55} & --- \\

\hline
\multicolumn{9}{l}{\footnotesize $^\ddagger$n.v. denotes not verified. Neumann series diverges under Euler discretization (see Remark~\ref{rem:lorenz_euler}).}
\end{tabular}
\end{table}

The integrated autocorrelation time is
\[
\tau_{\mathrm{ACF}} = 1 + 2\sum_{k=1}^{\infty} \frac{\operatorname{tr}\operatorname{Cov}(v(y_0),v(y_k))}{\operatorname{tr}\operatorname{Cov}(v(y_0))},
\]
estimated from trajectories of length $10^5$ with a Bartlett-window cutoff. It distinguishes drivers with similar marginals but markedly different temporal organization, such as sequential and shuffled Lorenz.

\begin{figure}[!htbp]
\centering
\includegraphics[width=0.86\linewidth]{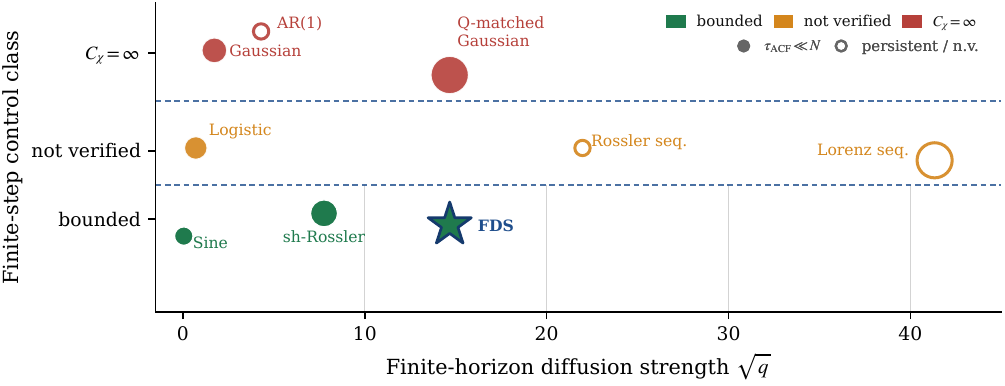}
\caption{Driver eligibility landscape for DPM++ at NFE=8 with 50k samples. Horizontal boundary lines and colors separate finite-step control categories. Open markers indicate drivers whose short-autocorrelation condition is persistent or not verified. Marker size encodes relative FID reduction over ODE. FDS lies in the bounded, moderate-\(Q\) regime selected by the rule.}
\label{fig:regime_landscape}
\end{figure}

Independent pool sampling moves Lorenz and R\"ossler into the short-memory, bounded-$C_\chi$ class. Shuffled-Lorenz supplies the larger diffusion scale relative to its remainder bound, giving the higher ranking score. Sequential variants retain long autocorrelation times at the target budget, as illustrated in Figure~\ref{fig:regime_landscape}.

\subsubsection{Visual Diagnostics of the Drivers}
\label{app:driver_visualization}
\begin{figure}[!htbp]
\centering
\includegraphics[width=\linewidth]{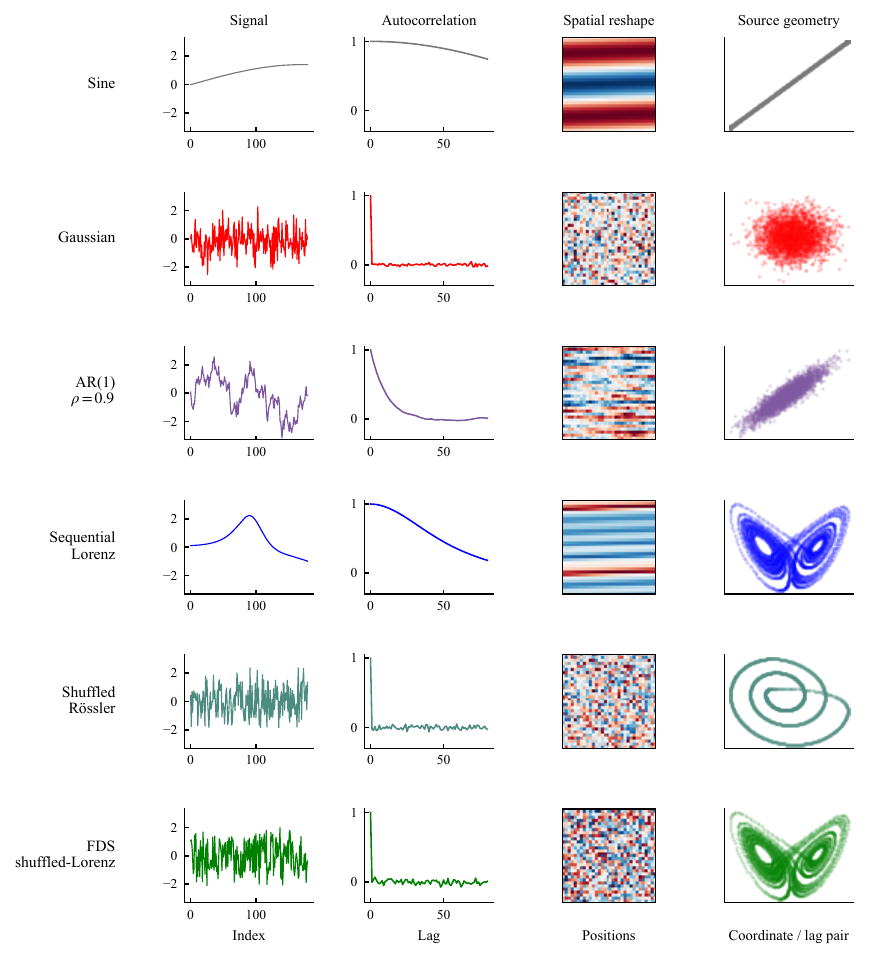}
\caption{Representative driver signals, autocorrelations, illustrative spatial reshapes, and source geometry. Sine, Gaussian, AR(1), and sequential Lorenz use 4,096 signal values. Shuffled examples use 1,366 independently sampled coordinates. ACF uses up to 80 lags.}
\label{fig:driver_diagnostics}
\end{figure}

Figure~\ref{fig:driver_diagnostics} compares the candidate families through centered, standardized signals and their autocorrelations. Illustrative $32\times32$ scalar-sequence reshapes show spatial patterns, while the geometry column displays lag pairs for sine, Gaussian, and AR(1), and attractor-coordinate pairs for chaotic sources. For shuffled drivers, independent pool sampling removes sequential memory while retaining the source-pool geometry. The spatial reshapes visualize the signals before the sampler-specific projection and clipping.

\subsection{FDS Algorithm}
\label{app:algorithm}

During sampling, the driver signal $y_k$ is drawn i.i.d.\ from a pre-generated pool of 500{,}000 Lorenz attractor states, so no sequential state update or online burn-in is required. The projected signal is centered and normalized before forming the kick $u_k = \sqrt{h}\,\tau_k\,\sigma_{t_k}\,\zeta_k$. Here $\zeta_k\in\mathbb R^d$ is the normalized projected signal, and $\sigma_{t_k}\ge0$ is the scalar backbone noise scale. The raw driver remains $\xi_k=y_k-\bar y\in\mathbb R^3$. The clipping step enforces the relative-amplitude cap $r_{\mathrm{eff}}(k)$ used in Algorithm~\ref{alg:tcs}.

\begin{algorithm}[!htbp]
\caption{Fast-Driver Sampler (FDS). Effective parameters are $p_{\mathrm{start}}, p_{\mathrm{end}}, r_{\max}$. Nominal pre-clipping values $\tau_0{=}0.3$, $\beta{=}0.01$ set the raw kick scale before the relative-amplitude cap.}
\label{alg:tcs}
\small
\textbf{Input.} Backbone sampler $\{\Phi_k\}_{k=0}^{N-1}$, noise schedule $\{\sigma_{t_k}\}$, pre-generated pool $\mathcal{P}$ of Lorenz attractor states with mean $\bar y$, hyperparameters $p_{\mathrm{start}}, p_{\mathrm{end}}, r_{\max}$.

\textbf{Output.} Generated sample $x_N$.

\begin{enumerate}
    \item Sample $x_0 \sim \mathcal{N}(0, \sigma_{t_0}^2 I)$. Set $h \leftarrow 1/N$ and $r_{\min}\leftarrow r_{\max}/2$.

    \item For $k = 0, 1, \dots, N-1$, repeat the following steps.
    \begin{enumerate}
        \item Compute $x_{k+1}^{\mathrm{ode}} \leftarrow \Phi_k(x_k)$. Sample $y_k \sim \mathrm{Unif}(\mathcal{P})$.
        \item Set $p_k\leftarrow(k+1)/N$. If $p_{\mathrm{start}}\leq p_k\leq p_{\mathrm{end}}$, compute the active kick.
        \[
        \tau_k \leftarrow \tau_0 (1{-}\beta)^k, \quad
        r_{\mathrm{eff}} \leftarrow r_{\max} - (r_{\max}{-}r_{\min})\tfrac{p_k-p_{\mathrm{start}}}{p_{\mathrm{end}}-p_{\mathrm{start}}}.
        \]
        Compute $\zeta_k \leftarrow \Pi(y_k-\bar y)$, subtract per-sample spatial mean, normalize to unit RMS.
        \[
        u_k \leftarrow \sqrt{h}\,\tau_k\,\sigma_{t_k}\,\zeta_k, \qquad
        \widetilde{u}_k \leftarrow \mathrm{Clip}(u_k,\; r_{\mathrm{eff}},\; x_{k+1}^{\mathrm{ode}}).
        \]
        Set $x_{k+1} \leftarrow x_{k+1}^{\mathrm{ode}} + \widetilde{u}_k$.
        \item Otherwise set $x_{k+1} \leftarrow x_{k+1}^{\mathrm{ode}}$.
    \end{enumerate}

    \item Return $x_N$.
\end{enumerate}
\end{algorithm}

\subsection{Hyperparameter Sensitivity}

\label{app:hyperparam}

\par\noindent\textbf{Lorenz system parameters.}
The Lorenz driver uses the classical parameter set $(\sigma_L, \rho_L, \beta_L) = (10, 28, 8/3)$, with integration step $\Delta t = 0.005$ and a 10{,}000-step burn-in before collecting the driver pool. These values define the standard chaotic regime of the Lorenz system~\cite{lorenz1963deterministic} and are fixed in all experiments. Pool centering defines the zero-mean raw observable $v(y)=y-\bar y$. Spatial centering is applied separately to the projected noise tensor before RMS normalization.
\par\noindent\textbf{FDS hyperparameters.}
FDS has two effective hyperparameters, the gate window $[p_{\mathrm{start}}, p_{\mathrm{end}}]$ and the amplitude cap $r_{\max}$. The gate window, driver choice, and core preprocessing settings, including centering, normalization, and offline pool construction, are fixed across architectures and datasets, so only $r_{\max}$ is selected per setting.

Table~\ref{tab:sensitivity} extends the main-text sensitivity summary in Table~\ref{tab:protocol_sensitivity} with Inception Score. The gate window shifts the Precision--Recall balance, while moderate ratio caps achieve the lowest FID in the sweep. These results motivate the shared gate and the per-setting caps below.

\begin{table}[!htbp]
\centering
\caption{Hyperparameter sensitivity, DPM++, DiT-XL/2, NFE=8, 5k samples, 1 seed.}
\label{tab:sensitivity}
\small
\renewcommand{\arraystretch}{1.2}
\begin{tabular}{@{}llrrrr@{}}
\toprule
Parameter & Value & FID $\downarrow$ & IS $\uparrow$ & Precision $\uparrow$ & Recall $\uparrow$ \\
\midrule
\multirow{3}{*}{Gate window}
& {[0.2, 0.8]} & 13.13 & 180.2 & 0.661 & 0.761 \\
& \textbf{[0.3, 0.7]} & \textbf{10.17} & \textbf{228.1} & \textbf{0.766} & \textbf{0.734} \\
& {[0.4, 0.6]} & 10.33 & 242.7 & 0.792 & 0.710 \\
\addlinespace[3pt]
\multirow{7}{*}{$r_{\max}$}
& 0.01 & 10.39 & \multicolumn{3}{c}{\textit{IS, Precision, and Recall omitted}} \\
& 0.02 & 10.37 & \multicolumn{3}{c}{---} \\
& 0.04 & 10.26 & \multicolumn{3}{c}{---} \\
& 0.06 & 10.17 & \multicolumn{3}{c}{---} \\
& \textbf{0.09} & \textbf{10.17} & \multicolumn{3}{c}{---} \\
& 0.12 & 11.26 & \multicolumn{3}{c}{---} \\
& 0.15 & 18.26 & \multicolumn{3}{c}{---} \\
\bottomrule
\end{tabular}
\end{table}

Table~\ref{tab:hyperparams} lists the selected starting caps, with ending cap $r_{\max}/2$. The DiT and EDM2 presets reduce the cap at larger budgets, while MS-COCO uses a fixed cap. For a new setting, a local sweep around the nearest preset adapts the amplitude while retaining the shared gate and preprocessing.

\begin{table}[!htbp]
\centering
\caption{Selected FDS ratio caps $r_{\max}$ used in the low-NFE curve experiments. Shared settings include gate window $[0.3, 0.7]$, $\tau_0{=}0.3$, $\beta{=}0.01$, and the shuffled-Lorenz driver. n.r. denotes a setting not run for that backbone.}
\label{tab:hyperparams}
\small
\setlength{\tabcolsep}{3.2pt}
\begin{tabular}{lcccccccccc}
\toprule
Backbone & 5 & 6 & 7 & 8 & 9 & 10 & 11 & 12 & 15 & 20 \\
\midrule
DiT-XL/2 (DPM++) & 0.09 & 0.09 & 0.09 & 0.09 & 0.06 & 0.04 & 0.04 & 0.04 & 0.03 & 0.02 \\
DiT-XL/2 (DDIM) & 0.09 & n.r. & n.r. & 0.09 & n.r. & 0.09 & n.r. & n.r. & n.r. & 0.02 \\
EDM2-img64-s & 0.09 & 0.09 & 0.09 & 0.09 & 0.09 & 0.09 & 0.06 & 0.06 & 0.03 & 0.03 \\
SD v1.5 (MS-COCO) & 0.09 & n.r. & n.r. & 0.09 & n.r. & 0.09 & n.r. & n.r. & n.r. & 0.09 \\
\bottomrule
\end{tabular}
\end{table}

\subsection{Computational Overhead}
\label{app:timing}

\begin{table}[H]
  \centering
  \caption{Computational overhead of FDS kick vs.\ DiT forward pass (DiT-XL/2-256, batch=4, 20 repeats after 5 warmup, CUDA events).}
  \label{tab:timing}
  \small
  \begin{tabular}{lcccc}
    \toprule
    NFE & Forward (ms) & Kick (ms) & Overhead (\%) & $< 10\%$? \\
    \midrule
    5  & 53.8 & 0.52 & 1.2 & \checkmark \\
    8  & 38.8 & 2.05 & 5.3 & \checkmark \\
    10 & 35.0 & 3.11 & 7.8 & \checkmark \\
    20 & 32.5 & 2.04 & 5.7 & \checkmark \\
    \bottomrule
  \end{tabular}
\end{table}

The overhead is dominated by GPU kernel launch latency for the normalization and clipping operations ($\sim$0.1\,ms each), not by offline Lorenz pool generation.
The measurements in Table~\ref{tab:timing} include these operations as executed in the evaluation implementation.
\subsection{Injection Protocol Analysis}
\label{app:injection_protocol}

This subsection spells out the injection protocol represented by the residual
term \(\eta_N^{\mathrm{clip}}\) in the main-text budget. Given a projected
driver sample, FDS first centers and RMS-normalizes it in the sampler state
space,
\[
\zeta_k=\mathcal{N}_{b}\bigl(\Pi_b(\xi_k)\bigr),
\qquad
u_k=g_k\sqrt{h}\,\tau_k\sigma_{t_k}\zeta_k ,
\]
where $\xi_k=y_k-\bar y$, $g_k=\mathbf{1}\{p_{\mathrm{start}}\le(k+1)/N\le p_{\mathrm{end}}\}$, and $b$ indexes the backbone interface. The operator $\mathcal N_b$ applies per-sample spatial centering and unit-RMS normalization. The raw kick is then clipped relative to the ODE proposal,
\[
\widetilde u_k
=
u_k
\min\!\left(
1,\,
\frac{r_{\mathrm{eff}}(k)\operatorname{RMS}(x_{k+1}^{\mathrm{ode}})}
{\operatorname{RMS}(u_k)+\epsilon}
\right),
\qquad
x_{k+1}=x_{k+1}^{\mathrm{ode}}+\widetilde u_k .
\]
The difference $u_k-\widetilde u_k$ accumulates in $C_N$, the clipping residual in Theorem~\ref{thm:error_bound}.

Normalization and clipping constrain amplitude while retaining driver-dependent directions and temporal structure. Table~\ref{tab:q_pipeline_full} tracks the realized scale through these operations. Shuffled-Lorenz achieves lower FID with a smaller post-clipping scale than the Gaussian controls, complementing the covariance-matching experiments.

\begin{table}[!htbp]
  \centering
\caption{Complete preprocessing diagnostics for DPM++ at NFE=8, $d=4096$. The Q-matched Gaussian uses $Q=Q_L^{\mathrm{red}}$. The scale columns are empirical protocol diagnostics and are not the finite-horizon \(\sqrt q\) for correlated drivers. $c_{0.999}^{\mathrm{norm}}$ is the 99.9th percentile after normalization. A dagger marks a truncated $C_\chi$ diagnostic.}
  \label{tab:q_pipeline_full}
  \scriptsize
  \setlength{\tabcolsep}{2pt}
  \begin{tabular}{@{}lrrrrrrrrr@{}}
    \toprule
    Driver & $s_{\mathrm{raw}}$ & $s_{\mathrm{center}}$ & $s_{\mathrm{norm}}$ & $s_{\mathrm{clip}}$ & $C_\chi^{\mathrm{raw}}$ & $c_{0.999}^{\mathrm{norm}}$ & FID & Precision / Recall \\
    \midrule
    Sine                     &  1.22 &  1.22 & 1.73 & 0.076 & $1.73$ & $1.41$ & 4.74 & .792 / .521 \\
    Logistic                 &  1.27 &  1.17 & 1.66 & 0.073 & $155^\dagger$ & $1.49$ & 4.66 & .791 / .526 \\
    Gaussian (i.i.d.)        &  1.73 &  1.73 & 1.73 & 0.076 & $\infty$ & $5.14$ & 4.61 & .791 / .530 \\
    AR(1) ($\rho{=}0.9$)    &  1.73 &  1.73 & 1.73 & 0.076 & $\infty$ & $5.08$ & 5.24 & .775 / .530 \\
    shuf-R\"{o}ssler         &  7.76 &  7.76 & 1.71 & 0.075 & $22.75$ & $6.13$ & 4.56 & .790 / .531 \\
    Q-matched Gaussian & 14.68 & 14.67 & 1.73 & 0.076 & $\infty$ & $5.27$ & 4.25 & .788 / .545 \\
    FDS (shuf-Lorenz)        & 14.67 & 14.67 & 1.03 & 0.045 & $34.65$ & $2.92$ & 3.95 & .779 / .553 \\
    R\"{o}ssler seq          &  2.13 &  2.12 & 0.47 & 0.021 & $1029^\dagger$ & $6.32$ & 5.05 & .778 / .531 \\
    Lorenz seq               &  7.49 &  6.45 & 0.46 & 0.020 & n.v. & $3.12$ & 4.33 & .767 / .565 \\
    \bottomrule
\end{tabular}
\end{table}

\par\noindent\textbf{Backbone-specific injection interface.}
Table~\ref{tab:state_mapping} specifies the projection into each backbone state. DiT and Stable Diffusion use latent-space injection, while EDM2 uses pixel-space injection. Stable Diffusion retains its classifier-free guidance and text conditioning. Each interface is fixed across NFE and driver comparisons.

\begin{table}[!htbp]
  \centering
  \caption{Backbone-specific injection interfaces used for FDS transfer experiments. Here $\xi_k\in\mathbb R^3$ is the centered shuffled-Lorenz driver, and $\mathcal N_b$ produces the centered, unit-RMS signal $\zeta_k$. The shared kick formula supplies the gate and amplitude, followed by ratio clipping.}
  \label{tab:state_mapping}
  \scriptsize
  \setlength{\tabcolsep}{5pt}
  \renewcommand{\arraystretch}{1.45}
  \begin{tabularx}{0.98\linewidth}{@{}p{0.22\linewidth}p{0.43\linewidth}X@{}}
    \toprule
    Setting & Injection interface used in FDS & Choice rationale \\
    \midrule
    DiT ImageNet-256 &
    \(\begin{aligned}
      x_k &\in \mathbb{R}^{C\times H\times W},\\
      \zeta_k &= \mathcal{N}_{\mathrm{DiT}}\!\left(\Pi_{\mathrm{lat}}^{\mathrm{DiT}}(\xi_k; C,H,W)\right)
    \end{aligned}\) &
    Match the DiT latent trajectory. \\
    EDM2 ImageNet-64 &
    \(\begin{aligned}
      x_k &\in \mathbb{R}^{3\times H\times W},\\
      \zeta_k &= \mathcal{N}_{\mathrm{EDM2}}\!\left(\Pi_{\mathrm{pix}}(\xi_k; H,W)\right)
    \end{aligned}\) &
    Match the pixel-space sampler state. \\
    SD v1.5 MS-COCO &
    \(\begin{aligned}
      x_k &\in \mathbb{R}^{C\times H\times W},\\
      \zeta_k &= \mathcal{N}_{\mathrm{SD}}\!\left(\Pi_{\mathrm{lat}}(\xi_k; C,H,W)\right)
    \end{aligned}\) &
    Preserve the guided latent trajectory. \\
    \bottomrule
  \end{tabularx}
\end{table}

\par\noindent\textbf{Gate and schedule.}
Injection is active when $0.3\le(k+1)/N\le0.7$, with $\tau_k=\tau_0(1-\beta)^k$ and $\beta=0.01$. Across the reported NFE range, the gate contains at most nine active steps, giving a within-window decay of at most $(1-0.01)^8\approx0.92$. The bounded, varying schedule is represented by the coefficient sequence $a_k$ in Assumption~\ref{ass:schedule}. All drivers within a backbone use the same gate and schedule.

\par
\begin{figure}[!htbp]
\centering
\includegraphics[width=\linewidth]{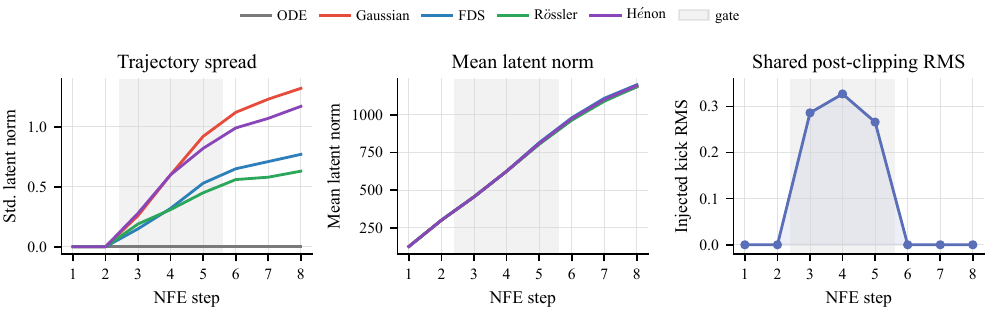}
\caption{
Trajectory diagnostics (DPM++, NFE$=8$, 100 seeds, random model outputs).
Left panel shows spread of latent norm across seeds.
Center panel shows mean latent norm trajectory.
Right panel shows the shared post-clipping RMS profile for corrected drivers.
The shaded region marks the gate window ($p_{\mathrm{start}}$--$p_{\mathrm{end}}$).
Compact-attractor drivers (FDS, R\"ossler) exhibit smaller trajectory spread than
Gaussian under the shared protocol.
}
\label{fig:trajectory_diag}
\end{figure}

\noindent\textbf{Trajectory diagnostics.}
In the synthetic DPM++ comparison in Figure~\ref{fig:trajectory_diag}, FDS and R\"ossler produce smaller latent-norm spread than Gaussian despite sharing its post-clipping RMS profile. The mean latent norm stays close to ODE. The diagnostic uses random model outputs and 100 seeds to isolate this trajectory response under a common amplitude constraint.

\par\noindent\textbf{Clipping residual and centering.}
The ratio cap maps the raw kick $u_k$ to
$\widetilde u_k=u_k-c_k$. In Appendix~\ref{app:main_theorems}, the proof of
Theorem~\ref{thm:error_bound} isolates clipping through
\[
C_N(t)=\sum_{j=0}^{\lfloor Nt\rfloor-1}(u_j-\widetilde u_j),
\]
so clipping enters the analysis as an explicit finite-step residual.
The ratio cap uses
$\max(\mathrm{RMS}(x_{k+1}^{\mathrm{ode}}),\epsilon)$, where
$\mathrm{RMS}(v)=\|v\|/\sqrt d$ and $\epsilon=10^{-6}$. Along the denoising
trajectory, $\mathrm{RMS}(x_{k+1}^{\mathrm{ode}})$ does not approach zero
inside the active window $[0.3,0.7]$. The floor is therefore inactive in the
reported experiments. As shown in Algorithm~\ref{alg:tcs}, this denominator is
used only by the clipping step.

Pool centering defines the observable in Assumption~\ref{ass:poisson}, and spatial centering prepares the projected tensor. State-dependent clipping can change the conditional mean of the applied kick, an effect captured by $C_N$.
\begin{figure}[!htbp]
  \centering
  \includegraphics[width=0.55\linewidth]{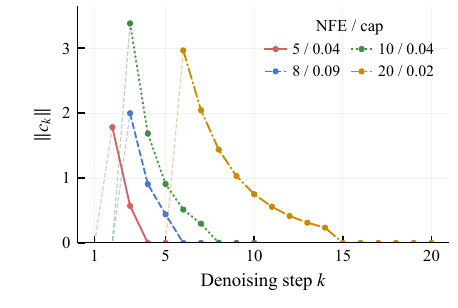}
  \caption{Per-step clipping error $\|c_k\|$ (mean$\pm$std) across NFE settings (FDS driver). Clipping error decreases in later steps within the measured trajectories.}
  \label{fig:cn_decay}
\end{figure}
Figure~\ref{fig:cn_decay} places most clipping error in the early injected steps, with smaller errors later in the trajectory.

\section{More Experimental Details and Ablations}
\label{app:experiments}

We report the full sampling results, followed by controls for covariance, spatial tiling, and finite-step driver behavior.

\subsection{Full Results and Sampler Compatibility}
\label{app:unipc}

\label{app:backbone_details}

\subsubsection{DiT}
\label{app:dit_full}

DiT-XL/2 is evaluated in latent space on class-conditional ImageNet-256 with guidance scale 1.5, using the injection interface summarized in Table~\ref{tab:state_mapping}. Table~\ref{tab:main_full} reports the complete DPM++ low-NFE curve, and Table~\ref{tab:dit_ddim} reports the DDIM anchor budgets. Table~\ref{tab:unipc_boundary} reports two injection interfaces for the UniPC predictor-corrector sampler.

\begin{table}[!htbp]
  \centering
  \caption{Complete DiT-XL/2 DPM++ low-NFE results on ImageNet-256 (50k samples, 5 seeds, mean$\pm$std). \textbf{Bold} marks the best FID/Recall per NFE.}
  \label{tab:main_full}
  \scriptsize
  \setlength{\tabcolsep}{2pt}
  \begin{tabular}{llccc@{\hskip 0.9em}llccc}
    \toprule
    \multicolumn{5}{c}{NFE 5--9} & \multicolumn{5}{c}{NFE 10--20} \\
    \cmidrule(r){1-5} \cmidrule(l){6-10}
    NFE & Method & FID$\downarrow$ & Prec.$\uparrow$ & Rec.$\uparrow$ &
    NFE & Method & FID$\downarrow$ & Prec.$\uparrow$ & Rec.$\uparrow$ \\
    \midrule
    5  & ODE & $16.49{\pm}0.11$ & $0.623{\pm}0.003$ & $0.443{\pm}0.004$ &
    10 & ODE & $4.38{\pm}0.02$ & $0.807{\pm}0.001$ & $0.527{\pm}0.003$ \\
       & SDE & $37.46{\pm}0.10$ & $0.455{\pm}0.002$ & $0.386{\pm}0.004$ &
       & SDE & $6.40{\pm}0.03$ & $0.764{\pm}0.002$ & $0.490{\pm}0.003$ \\
       & FDS & $\mathbf{16.15{\pm}0.10}$ & $0.624{\pm}0.002$ & $\mathbf{0.450{\pm}0.004}$ &
       & FDS & $\mathbf{4.00{\pm}0.02}$ & $0.803{\pm}0.001$ & $\mathbf{0.542{\pm}0.003}$ \\
    \midrule
    6  & ODE & $8.60{\pm}0.03$ & $0.720{\pm}0.000$ & $0.484{\pm}0.002$ &
    11 & ODE & $4.19{\pm}0.02$ & $0.813{\pm}0.001$ & $0.533{\pm}0.003$ \\
       & SDE & $22.49{\pm}0.19$ & $0.578{\pm}0.003$ & $0.408{\pm}0.001$ &
       & SDE & $4.37{\pm}0.03$ & $0.815{\pm}0.000$ & $0.505{\pm}0.001$ \\
       & FDS & $\mathbf{7.19{\pm}0.06}$ & $0.723{\pm}0.001$ & $\mathbf{0.518{\pm}0.005}$ &
       & FDS & $\mathbf{3.96{\pm}0.01}$ & $0.810{\pm}0.001$ & $\mathbf{0.543{\pm}0.004}$ \\
    \midrule
    7  & ODE & $5.79{\pm}0.04$ & $0.767{\pm}0.002$ & $0.509{\pm}0.001$ &
    12 & ODE & $4.04{\pm}0.01$ & $0.815{\pm}0.002$ & $0.536{\pm}0.002$ \\
       & SDE & $13.01{\pm}0.04$ & $0.673{\pm}0.001$ & $0.433{\pm}0.001$ &
       & SDE & $4.13{\pm}0.01$ & $0.827{\pm}0.001$ & $0.512{\pm}0.003$ \\
       & FDS & $\mathbf{5.27{\pm}0.04}$ & $0.767{\pm}0.001$ & $\mathbf{0.523{\pm}0.003}$ &
       & FDS & $\mathbf{3.76{\pm}0.02}$ & $0.809{\pm}0.001$ & $\mathbf{0.550{\pm}0.003}$ \\
    \midrule
    8  & ODE & $4.79{\pm}0.04$ & $0.792{\pm}0.003$ & $0.521{\pm}0.005$ &
    15 & ODE & $3.82{\pm}0.01$ & $0.820{\pm}0.002$ & $0.541{\pm}0.002$ \\
       & SDE & $10.54{\pm}0.08$ & $0.700{\pm}0.001$ & $0.459{\pm}0.003$ &
       & SDE & $3.83{\pm}0.06$ & $0.838{\pm}0.001$ & $0.523{\pm}0.002$ \\
       & FDS & $\mathbf{3.95{\pm}0.04}$ & $0.779{\pm}0.001$ & $\mathbf{0.553{\pm}0.003}$ &
       & FDS & $\mathbf{3.62{\pm}0.02}$ & $0.815{\pm}0.001$ & $\mathbf{0.554{\pm}0.006}$ \\
    \midrule
    9  & ODE & $4.46{\pm}0.02$ & $0.803{\pm}0.001$ & $0.525{\pm}0.002$ &
    20 & ODE & $3.62{\pm}0.03$ & $0.823{\pm}0.001$ & $0.549{\pm}0.002$ \\
       & SDE & $5.91{\pm}0.03$ & $0.780{\pm}0.001$ & $0.482{\pm}0.003$ &
       & SDE & $3.86{\pm}0.01$ & $0.817{\pm}0.003$ & $0.543{\pm}0.003$ \\
       & FDS & $\mathbf{3.90{\pm}0.02}$ & $0.795{\pm}0.002$ & $\mathbf{0.547{\pm}0.003}$ &
       & FDS & $\mathbf{3.46{\pm}0.02}$ & $0.816{\pm}0.002$ & $\mathbf{0.557{\pm}0.005}$ \\
    \bottomrule
  \end{tabular}
\end{table}

\begin{table}[!htbp]
  \centering
  \caption{DDIM anchor budgets on ImageNet-256 with DiT-XL/2 (50k samples, 5 seeds, mean$\pm$std). \textbf{Bold} marks the best FID/Recall per NFE.}
  \label{tab:dit_ddim}
  \small
  \setlength{\tabcolsep}{4pt}
  \begin{tabular}{clccc}
    \toprule
    NFE & Method & FID $\downarrow$ & Precision $\uparrow$ & Recall $\uparrow$ \\
    \midrule
    \multirow{2}{*}{5}
      & DDIM ODE & $38.72{\pm}0.20$ & $0.446{\pm}0.004$ & $0.435{\pm}0.003$ \\
      & DDIM FDS & $\mathbf{38.50{\pm}0.20}$ & $0.447{\pm}0.002$ & $\mathbf{0.436{\pm}0.002}$ \\
    \midrule
    \multirow{2}{*}{8}
      & DDIM ODE & $10.39{\pm}0.10$ & $0.696{\pm}0.002$ & $0.481{\pm}0.003$ \\
      & DDIM FDS & $\mathbf{9.96{\pm}0.08}$ & $0.699{\pm}0.002$ & $\mathbf{0.489{\pm}0.003}$ \\
    \midrule
    \multirow{2}{*}{10}
      & DDIM ODE & $6.25{\pm}0.05$ & $0.757{\pm}0.001$ & $0.505{\pm}0.004$ \\
      & DDIM FDS & $\mathbf{5.70{\pm}0.05}$ & $0.760{\pm}0.001$ & $\mathbf{0.517{\pm}0.004}$ \\
    \midrule
    \multirow{2}{*}{20}
      & DDIM ODE & $3.33{\pm}0.02$ & $0.818{\pm}0.002$ & $0.544{\pm}0.004$ \\
      & DDIM FDS & $\mathbf{3.07{\pm}0.02}$ & $0.816{\pm}0.001$ & $\mathbf{0.553{\pm}0.003}$ \\
    \bottomrule
  \end{tabular}
\end{table}

UniPC combines prediction and correction within its update. We evaluate FDS both after the complete update (post-injection) and through the predicted $\hat x_0$ used by the predictor and corrector (x0-injection). These two interfaces test whether the observed response changes with injection location.

\begin{table}[!htbp]
  \centering
  \caption{UniPC boundary case on ImageNet-256 (DiT-XL/2, 50k samples, 5 seeds, mean$\pm$std). Post-injection perturbs the completed update, while x0-injection perturbs the predicted clean sample. Both give similar metrics to the baseline.}
  \label{tab:unipc_boundary}
  \small
  \setlength{\tabcolsep}{4pt}
  \begin{tabular}{clccc}
    \toprule
    NFE & Method & FID $\downarrow$ & Precision $\uparrow$ & Recall $\uparrow$ \\
    \midrule
    \multirow{3}{*}{5}
      & UniPC ODE        & $19.32{\pm}0.08$ & $0.594{\pm}0.004$ & $0.433{\pm}0.006$ \\
      & UniPC FDS (post) & $19.34{\pm}0.07$ & $0.593{\pm}0.002$ & $0.435{\pm}0.005$ \\
      & UniPC FDS (x0)   & $19.32{\pm}0.10$ & $0.596{\pm}0.001$ & $0.429{\pm}0.003$ \\
    \midrule
    \multirow{3}{*}{8}
      & UniPC ODE        & $5.29{\pm}0.03$  & $0.780{\pm}0.003$ & $0.514{\pm}0.004$ \\
      & UniPC FDS (post) & $5.29{\pm}0.03$  & $0.779{\pm}0.001$ & $0.514{\pm}0.005$ \\
      & UniPC FDS (x0)   & $5.29{\pm}0.03$  & $0.780{\pm}0.002$ & $0.513{\pm}0.006$ \\
    \bottomrule
  \end{tabular}
\end{table}

Both interfaces give nearly unchanged FID and Recall at the tested budgets. The neutral response across injection locations suggests that transferring FDS to this predictor-corrector update requires more than relocating the kick.

\subsubsection{EDM2}
\label{app:edm2}

EDM2-img64-s generates ImageNet-64 images in pixel space. We use second-order DPM++ with the caps in Table~\ref{tab:hyperparams} and evaluate FID and DINOv2 Fr\'echet distance. Table~\ref{tab:edm2_full} reports all four samplers across the complete NFE grid.

TADA uses its official EDM2 implementation with the same model, NFE grid, seeds, and metrics as the other methods. ODE, SDE, and FDS share an EDM rho-7 grid and fixed second-order DPM++ update formulas.

At NFE$=4$, an additional evaluation with seeds 42--44 and 50,000 images per seed gives ODE/TADA/FDS FID of 25.76/24.68/25.56. FDS changes ODE FID only slightly and TADA remains strongest. The deterioration relative to NFE$=5$ locates the lower end of the observed useful budget range.

\begin{table}[!htbp]
  \centering
  \caption{Complete EDM2-img64-s low-NFE results (DPM++, 50k samples, 5 seeds, mean$\pm$std). DINOv2-FD is DINOv2 Fr\'echet distance. \textbf{Bold} marks the best FID/DINOv2-FD per NFE.}
  \label{tab:edm2_full}
  \scriptsize
  \setlength{\tabcolsep}{2pt}
  \begin{tabular}{llcc@{\hskip 1.2em}llcc}
    \toprule
    \multicolumn{4}{c}{NFE 5--9} & \multicolumn{4}{c}{NFE 10--20} \\
    \cmidrule(r){1-4} \cmidrule(l){5-8}
    NFE & Method & FID$\downarrow$ & DINOv2-FD$\downarrow$ &
    NFE & Method & FID$\downarrow$ & DINOv2-FD$\downarrow$ \\
    \midrule
    5  & ODE  & $14.23{\pm}0.06$ & $259.2{\pm}0.8$ &
    10 & ODE  & $3.14{\pm}0.03$ & $119.6{\pm}0.8$ \\
       & SDE  & $35.37{\pm}0.96$ & $443.6{\pm}6.2$ &
       & SDE  & $12.42{\pm}0.33$ & $206.2{\pm}5.9$ \\
       & TADA & $\mathbf{12.61{\pm}0.04}$ & $\mathbf{245.5{\pm}1.1}$ &
       & TADA & $3.37{\pm}0.02$ & $120.5{\pm}0.2$ \\
       & FDS  & $13.88{\pm}0.04$ & $255.0{\pm}0.5$ &
       & FDS  & $\mathbf{2.66{\pm}0.03}$ & $\mathbf{117.8{\pm}0.3}$ \\
    \midrule
    6  & ODE  & $8.79{\pm}0.07$ & $194.0{\pm}0.1$ &
    11 & ODE  & $2.78{\pm}0.02$ & $112.6{\pm}0.5$ \\
       & SDE  & $27.15{\pm}0.53$ & $366.9{\pm}6.6$ &
       & SDE  & $10.68{\pm}0.69$ & $185.6{\pm}3.9$ \\
       & TADA & $\mathbf{7.96{\pm}0.08}$ & $\mathbf{189.0{\pm}0.7}$ &
       & TADA & $3.01{\pm}0.02$ & $114.2{\pm}0.4$ \\
       & FDS  & $8.16{\pm}0.06$ & $189.8{\pm}0.4$ &
       & FDS  & $\mathbf{2.54{\pm}0.02}$ & $\mathbf{112.1{\pm}0.3}$ \\
    \midrule
    7  & ODE  & $6.10{\pm}0.04$ & $162.1{\pm}0.6$ &
    12 & ODE  & $2.54{\pm}0.01$ & $108.6{\pm}0.5$ \\
       & SDE  & $21.35{\pm}0.43$ & $311.2{\pm}5.2$ &
       & SDE  & $9.43{\pm}0.60$ & $168.0{\pm}3.3$ \\
       & TADA & $5.75{\pm}0.03$ & $\mathbf{158.8{\pm}0.7}$ &
       & TADA & $2.77{\pm}0.02$ & $109.9{\pm}0.2$ \\
       & FDS  & $\mathbf{5.66{\pm}0.03}$ & $158.9{\pm}0.4$ &
       & FDS  & $\mathbf{2.29{\pm}0.02}$ & $\mathbf{108.5{\pm}0.3}$ \\
    \midrule
    8  & ODE  & $4.55{\pm}0.03$ & $141.3{\pm}0.8$ &
    15 & ODE  & $2.13{\pm}0.01$ & $\mathbf{101.6{\pm}0.4}$ \\
       & SDE  & $17.56{\pm}0.48$ & $267.5{\pm}6.4$ &
       & SDE  & $6.98{\pm}0.48$ & $132.3{\pm}3.1$ \\
       & TADA & $4.55{\pm}0.02$ & $140.4{\pm}0.9$ &
       & TADA & $2.32{\pm}0.00$ & $102.1{\pm}0.4$ \\
       & FDS  & $\mathbf{4.00{\pm}0.04}$ & $\mathbf{137.5{\pm}0.7}$ &
       & FDS  & $\mathbf{2.06{\pm}0.01}$ & $101.8{\pm}0.4$ \\
    \midrule
    9  & ODE  & $3.71{\pm}0.03$ & $128.0{\pm}0.6$ &
    20 & ODE  & $1.86{\pm}0.01$ & $96.9{\pm}0.2$ \\
       & SDE  & $14.41{\pm}0.83$ & $234.5{\pm}5.3$ &
       & SDE  & $4.95{\pm}0.24$ & $104.7{\pm}2.2$ \\
       & TADA & $3.85{\pm}0.03$ & $128.7{\pm}0.4$ &
       & TADA & $2.00{\pm}0.01$ & $\mathbf{96.5{\pm}0.4}$ \\
       & FDS  & $\mathbf{3.14{\pm}0.03}$ & $\mathbf{125.3{\pm}0.2}$ &
       & FDS  & $\mathbf{1.80{\pm}0.01}$ & $97.7{\pm}0.2$ \\
    \bottomrule
  \end{tabular}
\end{table}

\begin{figure}[!htbp]
  \centering
  \includegraphics[width=\linewidth]{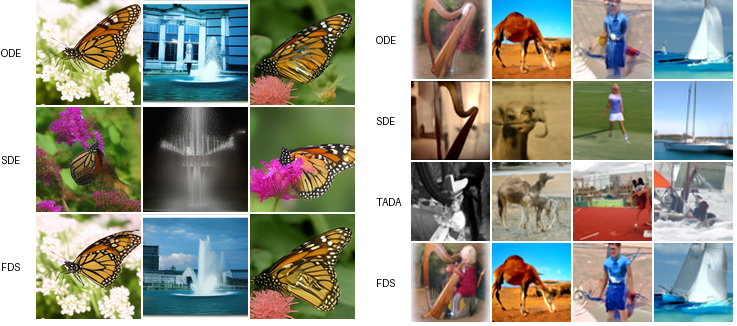}
  \caption{Visual comparison at NFE$=8$ across two architectures. The left block shows DiT-XL/2 in latent space. The right block shows EDM2-img64-s in pixel space. Each column shares the same initial noise across methods. SDE samples show visible quality degradation at this step budget, while FDS preserves detail comparable to ODE.}
  \label{fig:visual_side_by_side}
\end{figure}

Figure~\ref{fig:visual_side_by_side} shows samples from the same initial noise at NFE$=8$ for both DiT-XL/2 (latent space) and EDM2-img64-s (pixel space). On DiT, SDE samples exhibit noticeable desaturation and loss of fine detail, while FDS and ODE produce visually similar outputs. On EDM2, the same pattern holds across four classes, with TADA included as an additional baseline. The visual differences are consistent with the FID gaps reported in Tables~\ref{tab:main_full} and~\ref{tab:edm2_full}.

\subsubsection{MS-COCO}
\label{app:coco}

We evaluate Stable Diffusion v1.5 with DPM++ at $512\times512$ resolution, using 5,000 aligned COCO val2017 captions and matching reference statistics. All three methods use NFE $\in\{5,8,10,20\}$ and seeds 42--46. FDS retains the shuffled-Lorenz driver and the fixed transfer cap in Table~\ref{tab:hyperparams}.

Table~\ref{tab:coco} reports FID, Precision, and Recall. FDS improves all three metrics over ODE at every tested budget, while the SDE endpoint degrades substantially at low NFE.
\begin{table}[!htbp]
  \centering
  \caption{MS-COCO val2017 (SD v1.5, DPM++, 5k samples, 5 seeds, mean$\pm$std). Prec and Rec denote Precision and Recall.}
  \label{tab:coco}
  \scriptsize
  \setlength{\tabcolsep}{2pt}
  \begin{tabular}{llccc@{\hskip 0.8em}llccc}
    \toprule
    \multicolumn{4}{c}{NFE = 5} & & \multicolumn{4}{c}{NFE = 8} \\
    \cmidrule(r){1-4} \cmidrule(l){6-9}
    Method & FID$\downarrow$ & Prec$\uparrow$ & Rec$\uparrow$ & &
    Method & FID$\downarrow$ & Prec$\uparrow$ & Rec$\uparrow$ \\
    \midrule
    ODE          & $29.46{\pm}0.18$          & $0.622{\pm}0.006$ & $0.530{\pm}0.008$ & &
    ODE          & $26.10{\pm}0.13$          & $0.678{\pm}0.008$ & $0.577{\pm}0.011$ \\
    SDE          & $45.56{\pm}0.47$          & $0.454{\pm}0.006$ & $0.421{\pm}0.006$ & &
    SDE          & $31.81{\pm}0.20$          & $0.612{\pm}0.006$ & $0.502{\pm}0.007$ \\
    FDS          & $\mathbf{28.80}{\pm}0.26$ & $\mathbf{0.628{\pm}0.008}$ & $\mathbf{0.548{\pm}0.006}$ & &
    FDS          & $\mathbf{25.37}{\pm}0.12$ & $\mathbf{0.688{\pm}0.007}$ & $\mathbf{0.586{\pm}0.005}$ \\
    \midrule
    \multicolumn{4}{c}{NFE = 10} & & \multicolumn{4}{c}{NFE = 20} \\
    \cmidrule(r){1-4} \cmidrule(l){6-9}
    Method & FID$\downarrow$ & Prec$\uparrow$ & Rec$\uparrow$ & &
    Method & FID$\downarrow$ & Prec$\uparrow$ & Rec$\uparrow$ \\
    \midrule
    ODE          & $25.54{\pm}0.13$          & $0.697{\pm}0.002$ & $0.584{\pm}0.007$ & &
    ODE          & $24.60{\pm}0.19$          & $0.713{\pm}0.003$ & $0.609{\pm}0.008$ \\
    SDE          & $29.41{\pm}0.11$          & $0.652{\pm}0.006$ & $0.519{\pm}0.008$ & &
    SDE          & $26.95{\pm}0.11$          & $0.700{\pm}0.006$ & $0.569{\pm}0.005$ \\
    FDS          & $\mathbf{24.41}{\pm}0.15$ & $\mathbf{0.712{\pm}0.004}$ & $\mathbf{0.603{\pm}0.003}$ & &
    FDS          & $\mathbf{23.09}{\pm}0.22$ & $\mathbf{0.729{\pm}0.007}$ & $\mathbf{0.636{\pm}0.009}$ \\
    \bottomrule
  \end{tabular}
\end{table}
\begin{figure}[!htbp]
  \centering
  \includegraphics[width=0.82\linewidth]{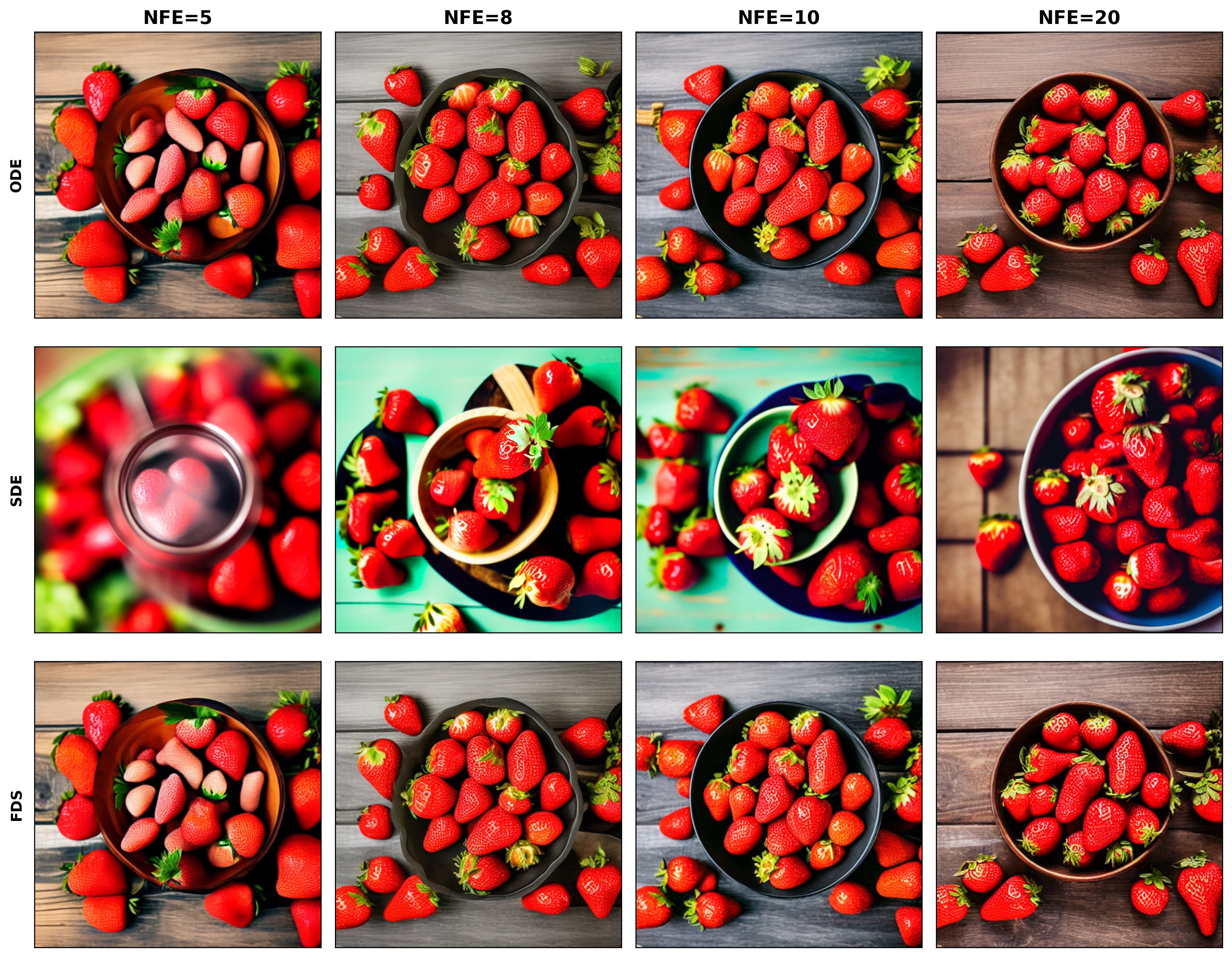}
  \caption{Visual comparison of ODE, SDE, and FDS on MS-COCO text-to-image generation across NFE values, using a strawberry still-life prompt. Each column uses the same prompt and initial noise across methods.}
  \label{fig:coco_visual}
\end{figure}

\par\noindent\textbf{Guidance scale robustness.}
To assess whether the improvement depends on the specific classifier-free guidance (CFG) scale used in the main evaluation ($\text{CFG}=7.5$), we run a single-seed ablation over CFG $\in \{5.0, 7.5, 10.0, 12.5\}$ at NFE $\in \{8, 20\}$ (Table~\ref{tab:cfg_ablation}).

\begin{table}[!htbp]
\centering
\caption{Classifier-free guidance (CFG) ablation on MS-COCO (SD v1.5, DPM++, FDS, 5k samples, seed=42). $\Delta$FID $=$ FDS $-$ ODE (negative = FDS better).}
\label{tab:cfg_ablation}
\small
\begin{tabular}{cccccccc}
\toprule
CFG & NFE & ODE FID & FDS FID & $\Delta$FID & ODE Recall & FDS Recall & $\Delta$Recall \\
\midrule
5.0  & 8  & 23.22 & 22.43 & $-0.80$ & 0.621 & 0.640 & $+0.019$ \\
5.0  & 20 & 21.95 & 20.80 & $-1.15$ & 0.649 & 0.675 & $+0.026$ \\
\midrule
7.5  & 8  & 26.08 & 25.44 & $-0.64$ & 0.585 & 0.600 & $+0.015$ \\
7.5  & 20 & 24.74 & 23.20 & $-1.54$ & 0.612 & 0.641 & $+0.029$ \\
\midrule
10.0 & 8  & 28.73 & 27.97 & $-0.76$ & 0.522 & 0.536 & $+0.014$ \\
10.0 & 20 & 26.69 & 25.05 & $-1.64$ & 0.572 & 0.598 & $+0.026$ \\
\midrule
12.5 & 8  & 31.82 & 31.08 & $-0.74$ & 0.498 & 0.498 & $\phantom{+}0.000$ \\
12.5 & 20 & 28.01 & 26.44 & $-1.57$ & 0.531 & 0.564 & $+0.033$ \\
\bottomrule
\end{tabular}
\end{table}

In this single-seed sweep, the FID improvement persists across all tested guidance scales and both budgets. Recall is more sensitive to the combination of strong guidance and few steps, with its gain vanishing at the strongest guidance setting at NFE$=8$.


\subsection{Mechanism Ablations}
\label{app:Mechanism-Ablations}
The driver ablation in Section~\ref{sec:exp_ablation} varies the driver while holding the injection protocol fixed. The following experiments examine a trajectory-level remainder proxy, covariance matching to sequential Lorenz, and spatial tiling.

\subsubsection{Observable-Based Remainder Proxy}
\label{app:RN_measurement}

To check whether the bounded/unbounded-$C_\chi$ distinction in Theorem~\ref{thm:error_bound} is visible on actual sampling trajectories, we evaluate an observable-based proxy of the coboundary remainder:
\[
\widetilde{R}_N(t)
:=
\frac{1}{\sqrt{N}}
\sum_{j=0}^{\lfloor Nt\rfloor-1}
a_j\bigl(\widetilde{\chi}(y_j)-\widetilde{\chi}(y_{j+1})\bigr),
\]
where $\widetilde{\chi}=v$ for bounded-state drivers and $\widetilde{\chi}(y)=y$ for Gaussian drivers. Table~\ref{tab:remainder_proxy} reports $\|\widetilde{R}_N\|$ under the main NFE$=8$ setting (1000 realizations).

\begin{table}[!htbp]
\centering
\caption{Observable-based remainder proxy $\|\widetilde{R}_N\|$ (NFE$=8$, 1000 realizations).}
\label{tab:remainder_proxy}
\small
\begin{tabular}{lcc}
\toprule
Driver & $C_\chi$ & $\|\widetilde{R}_N\|$ \\
\midrule
Sinusoidal & $1.73$ & 0.000 \\
shuffled-Lorenz & $34.65$ & 0.041 \\
Gaussian & $\infty$ & 0.056 \\
\bottomrule
\end{tabular}
\end{table}

The sinusoidal proxy is negligible, while shuffled-Lorenz lies between the periodic and Gaussian controls. This ordering links the driver comparison to the accumulated correction along a sampling trajectory.

\subsubsection{Lorenz-Q Gaussian Control (\texorpdfstring{$Q_L$}{QL})}
\label{app:tony_driver}

We estimate the sequential Lorenz covariance $Q_L$ from a long trajectory and draw
\[
z_k=L_Q\varepsilon_k,\qquad L_QL_Q^\top=Q_L,\qquad
\varepsilon_k\overset{\mathrm{i.i.d.}}{\sim}\mathcal N(0,I_3).
\]
The control uses the same spatial projection $\Pi$ and matched post-clipping kick RMS. It pairs sequential Lorenz with independent Gaussian injection at matched asymptotic covariance. The main Q-matched control instead uses the shuffled-Lorenz covariance $Q_L^{\mathrm{red}}$ (Table~\ref{tab:ablation}).

\begin{table}[!htbp]
\centering
\caption{
Lorenz-Q Gaussian control versus sequential Lorenz (DPM++, NFE$=8$, 50k samples, seed $=42$).
Both drivers are matched in asymptotic covariance, $Q=Q_L$.
The Lorenz-Q Gaussian control is i.i.d., whereas Lorenz is sequential.
}
\label{tab:tony}
\small
\begin{tabular}{lccc}
\toprule
Driver & FID $\downarrow$ & Precision $\uparrow$ & Recall $\uparrow$ \\
\midrule
Lorenz-Q Gaussian control & 4.237 & 0.793 & 0.548 \\
Lorenz (sequential)              & 4.278 & 0.766 & 0.564 \\
\bottomrule
\end{tabular}
\end{table}

At matched asymptotic covariance and kick RMS, the Gaussian control has slightly lower FID and higher Precision, while sequential Lorenz has higher Recall (Table~\ref{tab:tony}). Thus the covariance match preserves a difference in the quality--coverage operating point.

\begin{figure}[!htbp]
\centering
\includegraphics[width=0.55\linewidth]{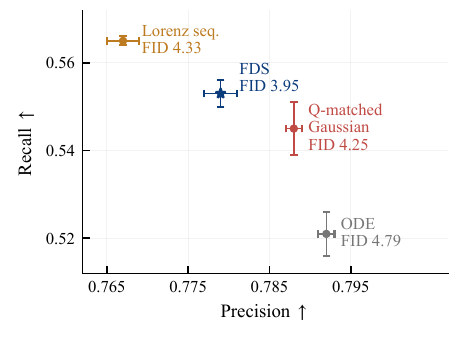}
\caption{Precision--Recall plane (DPM++, NFE$=8$, 50k samples, 5 seeds). Each point shows mean Precision and Recall. Error bars denote $\pm$std across seeds. FID is annotated next to each point. FDS (shuffled-Lorenz) attains the lowest FID in this comparison, Lorenz (sequential) attains the highest Recall, and the Q-matched Gaussian control does not reproduce both structured-driver behaviors under the shared injection protocol.}
\label{fig:prec_rec}
\end{figure}

\subsubsection{Temporal Structure versus Spatial Tiling}
\label{app:tiledgaussian}

To separate spatial structure from temporal structure, we construct a \emph{TiledGaussian} driver that tiles a 3D Gaussian vector across the latent tensor. It preserves i.i.d.\ sampling across time while introducing the same type of spatial tiling used by the Lorenz-based drivers.
Results are reported on 50k samples with seed=42, DPM++, and NFE=8.

\begin{table}[!htbp]
  \centering
  \caption{Spatial tiling vs.\ temporal structure (DPM++, NFE=8, 50k samples, seed=42).}
  \label{tab:tiledgaussian}
  \small
  \begin{tabular}{lccc}
    \toprule
    Driver & FID $\downarrow$ & Precision $\uparrow$ & Recall $\uparrow$ \\
    \midrule
    ODE & 4.769 & 0.792 & 0.527 \\
    Gaussian & 4.582 & 0.792 & 0.532 \\
    TiledGaussian & 4.239 & 0.788 & 0.534 \\
    Lorenz & 4.278 & 0.766 & 0.564 \\
    \bottomrule
  \end{tabular}
\end{table}

Spatial tiling improves Gaussian FID with little change in Precision or Recall in this single-seed experiment. Sequential Lorenz instead shifts the operating point toward greater Recall and lower Precision. Tiling thus contributes to the FID result, while driver choice also changes the quality--coverage trade-off.
\subsection{Cross-Driver Analysis and Proxy Calibration}
\label{app:cross_driver}

\subsubsection{Finite-Horizon Covariance Convergence}

\begin{figure}[H]
  \centering
  \includegraphics[width=0.50\linewidth]{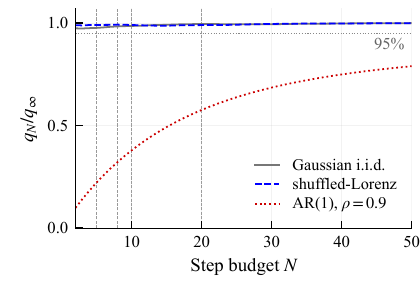}
  \caption{Finite-horizon covariance estimates versus step budget. AR(1) is normalized by the exact asymptotic value $v_\infty=19$ and remains below 95\% throughout the displayed range. For Gaussian and shuffled-Lorenz, the denominator is the empirical $q_{50}$ used as an asymptotic proxy. Vertical dashed lines mark experimental NFE values. All curves use length-$10^5$ sequences.}
  \label{fig:qn_convergence}
\end{figure}

For i.i.d.\ drivers, $Q_N=Q$ at every $N$ (Figure~\ref{fig:qn_convergence}). Stationary unit-variance AR(1) instead has per-coordinate finite-window variance
\[
v_N=\frac{1+\rho}{1-\rho}-\frac{2\rho(1-\rho^N)}{N(1-\rho)^2},\qquad v_\infty=\frac{1+\rho}{1-\rho}.
\]
At $\rho=0.9$, the theoretical covariance ratios $v_N/v_\infty$ are 32.6\% at $N=8$ and 58.4\% at $N=20$. The length-$10^5$ sequence estimates are 32.3\% and 57.6\%, respectively. The theoretical ratio reaches 95\% at $N=190$. Thus the persistent AR(1) driver remains far from its asymptotic covariance at the tested low-NFE budgets.

\subsubsection{Diffusion Strength, FID, and Recall}
\label{app:diffusion_recall}

\begin{figure}[!htbp]
\centering
\includegraphics[width=0.88\linewidth]{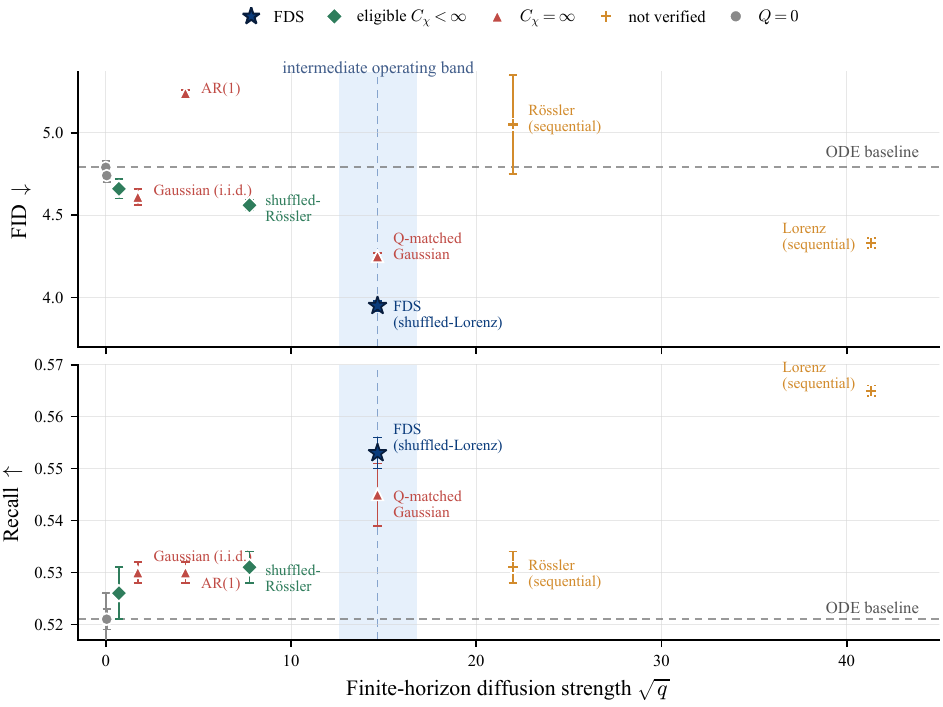}
\caption{FID and Recall versus $\sqrt{q}$, the finite-horizon diffusion strength (DPM++, NFE$=8$). The top panel shows FID, and the bottom panel shows Recall. Dashed horizontal lines mark the ODE baseline. The star marks FDS (shuffled-Lorenz), while color encodes driver class.}
\label{fig:diffusion_recall_tradeoff}
\end{figure}

Figure~\ref{fig:diffusion_recall_tradeoff} places the lowest FID at the intermediate FDS operating point, while sequential Lorenz trades higher FID for greater Recall.

\subsubsection{Higher-Order Shape Effects}
\label{app:higher_order_shape}

Shuffled-Lorenz and shuffled-R\"ossler have negative and positive excess kurtosis, respectively (Table~\ref{tab:driver_proxy}). Shape enters through task-dependent cumulant contractions (Remark~\ref{rem:edgeworth}), alongside differences in diffusion scale and Poisson bound.

\subsubsection{Ranking Score Justification and Numerical Values}
\label{app:ctrl_margin}

The common factor $2C_a+C_{\TV}$ in Theorem~\ref{thm:error_bound} drops out of the ranking under a fixed injection protocol.

For bounded i.i.d.\ drivers, $\chi=v$ and $Q_N=\operatorname{Cov}(v)$. Hence
\[
\mathcal M=\frac{\sqrt N}{\operatorname{crest}(v)},\qquad
\operatorname{crest}(v)=\frac{\|v\|_\infty}{\sqrt{\E\|v\|^2}}\ge1.
\]
Constant-norm drivers attain $\mathcal M=\sqrt N$, so distinct distributions can tie despite differences in geometry and higher-order statistics.

Table~\ref{tab:margin_values} compares scores with FID gains.

\begin{table}[H]
\centering
\small
\caption{Ranking scores and truncated diagnostics (DPM++, NFE${}=8$). Daggers denote scores computed from $\widehat C_{\chi,J}$ for sequential drivers.}
\label{tab:margin_values}
\begin{tabular}{lcccc}
\toprule
Driver & $\sqrt{q_\ell}$ & $C_{\chi,\ell}/\sqrt{N}$ & $\mathcal{M}_\ell$ & $\Delta$FID \\
\midrule
FDS (shuffled-Lorenz) & 14.67 & 12.25 & 1.20 & $+0.84$ \\
shuffled-R\"ossler    &  7.76 &  8.04 & 0.96 & $+0.23$ \\
Logistic map          &  0.71 & $54.80^\dagger$ & $0.013^\dagger$ & $+0.13$ \\
H\'enon map           &  0.75 & $59.04^\dagger$ & $0.013^\dagger$ & $+0.11$ \\
\bottomrule
\end{tabular}
\end{table}

For these i.i.d.\ drivers, $\mathcal M\propto\sqrt N$. The score compares fluctuation and remainder scales, while task-dependent curvature, geometry, and higher-order shape determine quality gains.

\clearpage
\setlength{\parskip}{5.5pt}

\section*{NeurIPS Paper Checklist}

\begin{enumerate}

\item {\bf Claims}
    \item[] Question: Do the main claims made in the abstract and introduction accurately reflect the paper's contributions and scope?
    \item[] Answer: \answerYes{}
    \item[] Justification: Abstract and introduction clearly state the three contributions, spectrum characterization via $Q$, regime characterization jointly determined by $Q$ and $C_\chi$, and the favorable-driver design principle instantiated as FDS. The evaluated scope covers few-step sampling on DiT and EDM2, with transfer experiments on DDIM and text-to-image generation.
    \item[] Guidelines:
    \begin{itemize}
        \item The answer \answerNA{} means that the abstract and introduction do not include the claims made in the paper.
        \item The abstract and/or introduction should clearly state the claims made, including the contributions made in the paper and important assumptions and limitations. A \answerNo{} or \answerNA{} answer to this question will not be perceived well by the reviewers.
        \item The claims made should match theoretical and experimental results, and reflect how much the results can be expected to generalize to other settings.
        \item It is fine to include aspirational goals as motivation as long as it is clear that these goals are not attained by the paper.
    \end{itemize}

\item {\bf Limitations}
    \item[] Question: Does the paper discuss the limitations of the work performed by the authors?
    \item[] Answer: \answerYes{}
    \item[] Justification: \S\ref{sec:regime} discusses covariance geometry and dimension dependence. \S\ref{sec:exp_transfer} reports the UniPC result, Appendix~\ref{app:injection_protocol} analyzes clipping, and Appendix~\ref{app:edm2} reports the NFE$=4$ result. \S\ref{sec:discussion} identifies richer driver geometries and extensions to distilled models as open directions.
    \item[] Guidelines:
    \begin{itemize}
        \item The answer \answerNA{} means that the paper has no limitation while the answer \answerNo{} means that the paper has limitations, but those are not discussed in the paper.
        \item The authors are encouraged to create a separate ``Limitations'' section in their paper.
        \item The paper should point out any strong assumptions and how robust the results are to violations of these assumptions (e.g., independence assumptions, noiseless settings, model well-specification, asymptotic approximations only holding locally). The authors should reflect on how these assumptions might be violated in practice and what the implications would be.
        \item The authors should reflect on the scope of the claims made, e.g., if the approach was only tested on a few datasets or with a few runs. In general, empirical results often depend on implicit assumptions, which should be articulated.
        \item The authors should reflect on the factors that influence the performance of the approach. For example, a facial recognition algorithm may perform poorly when image resolution is low or images are taken in low lighting. Or a speech-to-text system might not be used reliably to provide closed captions for online lectures because it fails to handle technical jargon.
        \item The authors should discuss the computational efficiency of the proposed algorithms and how they scale with dataset size.
        \item If applicable, the authors should discuss possible limitations of their approach to address problems of privacy and fairness.
        \item While the authors might fear that complete honesty about limitations might be used by reviewers as grounds for rejection, a worse outcome might be that reviewers discover limitations that aren't acknowledged in the paper. The authors should use their best judgment and recognize that individual actions in favor of transparency play an important role in developing norms that preserve the integrity of the community. Reviewers will be specifically instructed to not penalize honesty concerning limitations.
    \end{itemize}

\item {\bf Theory assumptions and proofs}
    \item[] Question: For each theoretical result, does the paper provide the full set of assumptions and a complete (and correct) proof?
    \item[] Answer: \answerYes{}
    \item[] Justification: Assumptions are summarized in \S\ref{sec:analysis} and stated formally in Appendix~\ref{app:system_model}. Full proofs of Theorems~\ref{thm:ode_recovery}, \ref{thm:sde_limit}, and \ref{thm:error_bound} are in Appendix~\ref{app:main_theorems}, with the benefit decomposition in Appendix~\ref{sec:benefit_decomposition}.
    \item[] Guidelines:
    \begin{itemize}
        \item The answer \answerNA{} means that the paper does not include theoretical results.
        \item All the theorems, formulas, and proofs in the paper should be numbered and cross-referenced.
        \item All assumptions should be clearly stated or referenced in the statement of any theorems.
        \item The proofs can either appear in the main paper or the supplemental material, but if they appear in the supplemental material, the authors are encouraged to provide a short proof sketch to provide intuition.
        \item Inversely, any informal proof provided in the core of the paper should be complemented by formal proofs provided in appendix or supplemental material.
        \item Theorems and Lemmas that the proof relies upon should be properly referenced.
    \end{itemize}

    \item {\bf Experimental result reproducibility}
    \item[] Question: Does the paper fully disclose all the information needed to reproduce the main experimental results of the paper to the extent that it affects the main claims and/or conclusions of the paper (regardless of whether the code and data are provided or not)?
    \item[] Answer: \answerYes{}
    \item[] Justification: All hyperparameters, model checkpoints (public DiT-XL/2-256, EDM2-img64-s, and SD v1.5), and evaluation protocols are specified in \S\ref{sec:experiments}, Appendix~\ref{app:method}, Appendix~\ref{app:experiments}, and Appendix~\ref{app:coco} (MS-COCO generalization). COCO hyperparameters are specified separately.
    \item[] Guidelines:
    \begin{itemize}
        \item The answer \answerNA{} means that the paper does not include experiments.
        \item If the paper includes experiments, a \answerNo{} answer to this question will not be perceived well by the reviewers: Making the paper reproducible is important, regardless of whether the code and data are provided or not.
        \item If the contribution is a dataset and\slash or model, the authors should describe the steps taken to make their results reproducible or verifiable.
        \item Depending on the contribution, reproducibility can be accomplished in various ways. For example, if the contribution is a novel architecture, describing the architecture fully might suffice, or if the contribution is a specific model and empirical evaluation, it may be necessary to either make it possible for others to replicate the model with the same dataset, or provide access to the model. In general. releasing code and data is often one good way to accomplish this, but reproducibility can also be provided via detailed instructions for how to replicate the results, access to a hosted model (e.g., in the case of a large language model), releasing of a model checkpoint, or other means that are appropriate to the research performed.
        \item While NeurIPS does not require releasing code, the conference does require all submissions to provide some reasonable avenue for reproducibility, which may depend on the nature of the contribution. For example
        \begin{enumerate}
            \item If the contribution is primarily a new algorithm, the paper should make it clear how to reproduce that algorithm.
            \item If the contribution is primarily a new model architecture, the paper should describe the architecture clearly and fully.
            \item If the contribution is a new model (e.g., a large language model), then there should either be a way to access this model for reproducing the results or a way to reproduce the model (e.g., with an open-source dataset or instructions for how to construct the dataset).
            \item We recognize that reproducibility may be tricky in some cases, in which case authors are welcome to describe the particular way they provide for reproducibility. In the case of closed-source models, it may be that access to the model is limited in some way (e.g., to registered users), but it should be possible for other researchers to have some path to reproducing or verifying the results.
        \end{enumerate}
    \end{itemize}

\item {\bf Open access to data and code}
    \item[] Question: Does the paper provide open access to the data and code, with sufficient instructions to faithfully reproduce the main experimental results, as described in supplemental material?
    \item[] Answer: \answerYes{}
    \item[] Justification: The FDS reference implementation, presets, and experiment runners are publicly available in our \href{https://github.com/boolyes1/FDS}{GitHub repository}, with setup and execution instructions in its README. The paper provides pseudocode, hyperparameters, protocols, and reproduction details. The DiT-XL/2-256, EDM2-img64-s, and SD v1.5 models, ImageNet reference set, and MS-COCO val2017 are publicly available.
    \item[] Guidelines:
    \begin{itemize}
        \item The answer \answerNA{} means that paper does not include experiments requiring code.
        \item Please see the NeurIPS code and data submission guidelines (\url{https://neurips.cc/public/guides/CodeSubmissionPolicy}) for more details.
        \item While we encourage the release of code and data, we understand that this might not be possible, so \answerNo{} is an acceptable answer. Papers cannot be rejected simply for not including code, unless this is central to the contribution (e.g., for a new open-source benchmark).
        \item The instructions should contain the exact command and environment needed to run to reproduce the results. See the NeurIPS code and data submission guidelines (\url{https://neurips.cc/public/guides/CodeSubmissionPolicy}) for more details.
        \item The authors should provide instructions on data access and preparation, including how to access the raw data, preprocessed data, intermediate data, and generated data, etc.
        \item The authors should provide scripts to reproduce all experimental results for the new proposed method and baselines. If only a subset of experiments are reproducible, they should state which ones are omitted from the script and why.
        \item At submission time, to preserve anonymity, the authors should release anonymized versions (if applicable).
        \item Providing as much information as possible in supplemental material (appended to the paper) is recommended, but including URLs to data and code is permitted.
    \end{itemize}

\item {\bf Experimental setting/details}
    \item[] Question: Does the paper specify all the training and test details (e.g., data splits, hyperparameters, how they were chosen, type of optimizer) necessary to understand the results?
    \item[] Answer: \answerYes{}
    \item[] Justification: Full experimental setup in \S\ref{sec:experiments}, Appendix~\ref{app:experiments}, and Appendix~\ref{app:coco} (MS-COCO text-to-image generalization with SD v1.5, DPM++, 5k samples, 5 seeds, NFE $\in\{5,8,10,20\}$).
    \item[] Guidelines:
    \begin{itemize}
        \item The answer \answerNA{} means that the paper does not include experiments.
        \item The experimental setting should be presented in the core of the paper to a level of detail that is necessary to appreciate the results and make sense of them.
        \item The full details can be provided either with the code, in appendix, or as supplemental material.
    \end{itemize}

\item {\bf Experiment statistical significance}
    \item[] Question: Does the paper report error bars suitably and correctly defined or other appropriate information about the statistical significance of the experiments?
    \item[] Answer: \answerYes{}
    \item[] Justification: Main results report mean$\pm$std over 5 seeds. Precision and Recall are reported with the same seed aggregation where applicable.
    \item[] Guidelines:
    \begin{itemize}
        \item The answer \answerNA{} means that the paper does not include experiments.
        \item The authors should answer \answerYes{} if the results are accompanied by error bars, confidence intervals, or statistical significance tests, at least for the experiments that support the main claims of the paper.
        \item The factors of variability that the error bars are capturing should be clearly stated (for example, train/test split, initialization, random drawing of some parameter, or overall run with given experimental conditions).
        \item The method for calculating the error bars should be explained (closed form formula, call to a library function, bootstrap, etc.)
        \item The assumptions made should be given (e.g., Normally distributed errors).
        \item It should be clear whether the error bar is the standard deviation or the standard error of the mean.
        \item It is OK to report 1-sigma error bars, but one should state it. The authors should preferably report a 2-sigma error bar than state that they have a 96\% CI, if the hypothesis of Normality of errors is not verified.
        \item For asymmetric distributions, the authors should be careful not to show in tables or figures symmetric error bars that would yield results that are out of range (e.g., negative error rates).
        \item If error bars are reported in tables or plots, the authors should explain in the text how they were calculated and reference the corresponding figures or tables in the text.
    \end{itemize}

\item {\bf Experiments compute resources}
    \item[] Question: For each experiment, does the paper provide sufficient information on the computer resources (type of compute workers, memory, time of execution) needed to reproduce the experiments?
    \item[] Answer: \answerNo{}
    \item[] Justification: Appendix~\ref{app:timing} (Table~\ref{tab:timing}) reports the FDS kick overhead, $1.2$--$7.8\%$ of the DiT forward pass across NFE $\in\{5,8,10,20\}$. The paper does not provide a complete accounting of hardware type, memory, wall-clock time, and total project compute for every experiment.
    \item[] Guidelines:
    \begin{itemize}
        \item The answer \answerNA{} means that the paper does not include experiments.
        \item The paper should indicate the type of compute workers CPU or GPU, internal cluster, or cloud provider, including relevant memory and storage.
        \item The paper should provide the amount of compute required for each of the individual experimental runs as well as estimate the total compute.
        \item The paper should disclose whether the full research project required more compute than the experiments reported in the paper (e.g., preliminary or failed experiments that didn't make it into the paper).
    \end{itemize}

\item {\bf Code of ethics}
    \item[] Question: Does the research conducted in the paper conform, in every respect, with the NeurIPS Code of Ethics \url{https://neurips.cc/public/EthicsGuidelines}?
    \item[] Answer: \answerYes{}
    \item[] Justification: The work uses public generative-model benchmarks and does not involve human subjects, private data, new datasets, or new model release.
    \item[] Guidelines:
    \begin{itemize}
        \item The answer \answerNA{} means that the authors have not reviewed the NeurIPS Code of Ethics.
        \item If the authors answer \answerNo, they should explain the special circumstances that require a deviation from the Code of Ethics.
        \item The authors should make sure to preserve anonymity (e.g., if there is a special consideration due to laws or regulations in their jurisdiction).
    \end{itemize}

\item {\bf Broader impacts}
    \item[] Question: Does the paper discuss both potential positive societal impacts and negative societal impacts of the work performed?
    \item[] Answer: \answerYes{}
    \item[] Justification: The positive impact is more efficient few-step sampling. Negative impacts are inherited from general image generation risks, including misuse of generated images. The paper does not release a new model or dataset.
    \item[] Guidelines:
    \begin{itemize}
        \item The answer \answerNA{} means that there is no societal impact of the work performed.
        \item If the authors answer \answerNA{} or \answerNo, they should explain why their work has no societal impact or why the paper does not address societal impact.
        \item Examples of negative societal impacts include potential malicious or unintended uses (e.g., disinformation, generating fake profiles, surveillance), fairness considerations (e.g., deployment of technologies that could make decisions that unfairly impact specific groups), privacy considerations, and security considerations.
        \item The conference expects that many papers will be foundational research and not tied to particular applications, let alone deployments. However, if there is a direct path to any negative applications, the authors should point it out. For example, it is legitimate to point out that an improvement in the quality of generative models could be used to generate Deepfakes for disinformation. On the other hand, it is not needed to point out that a generic algorithm for optimizing neural networks could enable people to train models that generate Deepfakes faster.
        \item The authors should consider possible harms that could arise when the technology is being used as intended and functioning correctly, harms that could arise when the technology is being used as intended but gives incorrect results, and harms following from (intentional or unintentional) misuse of the technology.
        \item If there are negative societal impacts, the authors could also discuss possible mitigation strategies (e.g., gated release of models, providing defenses in addition to attacks, mechanisms for monitoring misuse, mechanisms to monitor how a system learns from feedback over time, improving the efficiency and accessibility of ML).
    \end{itemize}

\item {\bf Safeguards}
    \item[] Question: Does the paper describe safeguards that have been put in place for responsible release of data or models that have a high risk for misuse (e.g., pre-trained language models, image generators, or scraped datasets)?
    \item[] Answer: \answerNA{}
    \item[] Justification: No new model or dataset with high misuse risk is released.
    \item[] Guidelines:
    \begin{itemize}
        \item The answer \answerNA{} means that the paper poses no such risks.
        \item Released models that have a high risk for misuse or dual-use should be released with necessary safeguards to allow for controlled use of the model, for example by requiring that users adhere to usage guidelines or restrictions to access the model or implementing safety filters.
        \item Datasets that have been scraped from the Internet could pose safety risks. The authors should describe how they avoided releasing unsafe images.
        \item We recognize that providing effective safeguards is challenging, and many papers do not require this, but we encourage authors to take this into account and make a best faith effort.
    \end{itemize}

\item {\bf Licenses for existing assets}
    \item[] Question: Are the creators or original owners of assets (e.g., code, data, models), used in the paper, properly credited and are the license and terms of use explicitly mentioned and properly respected?
    \item[] Answer: \answerYes{}
    \item[] Justification: DiT uses CC BY-NC 4.0, EDM2 uses CC BY-NC-SA 4.0, and Stable Diffusion v1.5 uses CreativeML Open RAIL-M. TADA uses the Apple software license distributed with its code. ImageNet is subject to its research-use terms, while COCO annotations use CC BY 4.0 and its images retain their original copyrights and Flickr terms of use.
    \item[] Guidelines:
    \begin{itemize}
        \item The answer \answerNA{} means that the paper does not use existing assets.
        \item The authors should cite the original paper that produced the code package or dataset.
        \item The authors should state which version of the asset is used and, if possible, include a URL.
        \item The name of the license (e.g., CC-BY 4.0) should be included for each asset.
        \item For scraped data from a particular source (e.g., website), the copyright and terms of service of that source should be provided.
        \item If assets are released, the license, copyright information, and terms of use in the package should be provided. For popular datasets, \url{paperswithcode.com/datasets} has curated licenses for some datasets. Their licensing guide can help determine the license of a dataset.
        \item For existing datasets that are re-packaged, both the original license and the license of the derived asset (if it has changed) should be provided.
        \item If this information is not available online, the authors are encouraged to reach out to the asset's creators.
    \end{itemize}

\item {\bf New assets}
    \item[] Question: Are new assets introduced in the paper well documented and is the documentation provided alongside the assets?
    \item[] Answer: \answerYes{}
    \item[] Justification: The released FDS code is documented in the \href{https://github.com/boolyes1/FDS}{repository README}, including dependencies, required external assets, presets, and example commands. No new dataset or model is released.
    \item[] Guidelines:
    \begin{itemize}
        \item The answer \answerNA{} means that the paper does not release new assets.
        \item Researchers should communicate the details of the dataset\slash code\slash model as part of their submissions via structured templates. This includes details about training, license, limitations, etc.
        \item The paper should discuss whether and how consent was obtained from people whose asset is used.
        \item At submission time, remember to anonymize your assets (if applicable). You can either create an anonymized URL or include an anonymized zip file.
    \end{itemize}

\item {\bf Crowdsourcing and research with human subjects}
    \item[] Question: For crowdsourcing experiments and research with human subjects, does the paper include the full text of instructions given to participants and screenshots, if applicable, as well as details about compensation (if any)?
    \item[] Answer: \answerNA{}
    \item[] Justification: No human subjects involved.
    \item[] Guidelines:
    \begin{itemize}
        \item The answer \answerNA{} means that the paper does not involve crowdsourcing nor research with human subjects.
        \item Including this information in the supplemental material is fine, but if the main contribution of the paper involves human subjects, then as much detail as possible should be included in the main paper.
        \item According to the NeurIPS Code of Ethics, workers involved in data collection, curation, or other labor should be paid at least the minimum wage in the country of the data collector.
    \end{itemize}

\item {\bf Institutional review board (IRB) approvals or equivalent for research with human subjects}
    \item[] Question: Does the paper describe potential risks incurred by study participants, whether such risks were disclosed to the subjects, and whether Institutional Review Board (IRB) approvals (or an equivalent approval/review based on the requirements of your country or institution) were obtained?
    \item[] Answer: \answerNA{}
    \item[] Justification: No human subjects involved.
    \item[] Guidelines:
    \begin{itemize}
        \item The answer \answerNA{} means that the paper does not involve crowdsourcing nor research with human subjects.
        \item Depending on the country in which research is conducted, IRB approval (or equivalent) may be required for any human subjects research. If you obtained IRB approval, you should clearly state this in the paper.
        \item We recognize that the procedures for this may vary significantly between institutions and locations, and we expect authors to adhere to the NeurIPS Code of Ethics and the guidelines for their institution.
        \item For initial submissions, do not include any information that would break anonymity (if applicable), such as the institution conducting the review.
    \end{itemize}

\item {\bf Declaration of LLM usage}
    \item[] Question: Does the paper describe the usage of LLMs if it is an important, original, or non-standard component of the core methods in this research? Note that if the LLM is used only for writing, editing, or formatting purposes and does \emph{not} impact the core methodology, scientific rigor, or originality of the research, declaration is not required.
    \item[] Answer: \answerNA{}
    \item[] Justification: LLMs were not used as a core component of the method.
    \item[] Guidelines:
    \begin{itemize}
        \item The answer \answerNA{} means that the core method development in this research does not involve LLMs as any important, original, or non-standard components.
        \item Please refer to our LLM policy in the NeurIPS handbook for what should or should not be described.
    \end{itemize}

\end{enumerate}

\end{document}